\documentclass[letterpaper]{article} 
\usepackage[preprint]{aaai2027}  
\usepackage[hyphens]{url}  
\usepackage{graphicx} 
\usepackage{natbib}  
\usepackage{caption} 
\usepackage{algorithm}
\usepackage{algpseudocode}
\usepackage{adjustbox}

\usepackage{colortbl}
\usepackage{booktabs}
\usepackage{multirow}
\usepackage{amsfonts}
\usepackage{enumitem}
\usepackage{xcolor}
\usepackage{pifont}

\usepackage{cuted}
\newcommand{\cmark}{\textcolor{green!80!black}{\ding{51}}}

\usepackage{amsmath}
\newcommand{\djkim}[1]{\textcolor{black}{#1}}
\definecolor{shchoic}{RGB}{177, 44, 0}

\usepackage{newfloat}
\usepackage{listings}
\DeclareCaptionStyle{ruled}{labelfont=normalfont,labelsep=colon,strut=off} 
\floatstyle{ruled}
\newfloat{listing}{tb}{lst}{}
\floatname{listing}{Listing}

\usepackage{booktabs}

\title{Hypersphere-Aware Modality Decomposition \\in Vision-Language Joint Embedding Space}
\author{
    Hyunwoo Oh\textsuperscript{\rm 1},
    Si-Woo Kim\textsuperscript{\rm 1},
    Seunghee Choi\textsuperscript{\rm 1},
    Sungho Koh\textsuperscript{\rm 1},
    MinJu Jeon\textsuperscript{\rm 1},\\
    Myoungho Oh\textsuperscript{\rm 2},
    U Jin Choi\textsuperscript{\rm 3},
    Dong-Jin Kim\textsuperscript{\rm 1}\corresponding
}
\affiliations{
    \textsuperscript{\rm 1}Hanyang University, South Korea, \textsuperscript{\rm 2}AIWORLD, South Korea,     \textsuperscript{\rm 3}KAIST, South Korea\\
    \{komjii, boreng0817, ermitaju1, ksh000906, mnju5026, djdkim\}@hanyang.ac.kr,\\
    mhoh3966@aiworldbest.com, ujchoi@kaist.ac.kr
}

\begin{document}

\maketitle

\begin{strip}
    \centering
    \includegraphics[width=0.85\linewidth]{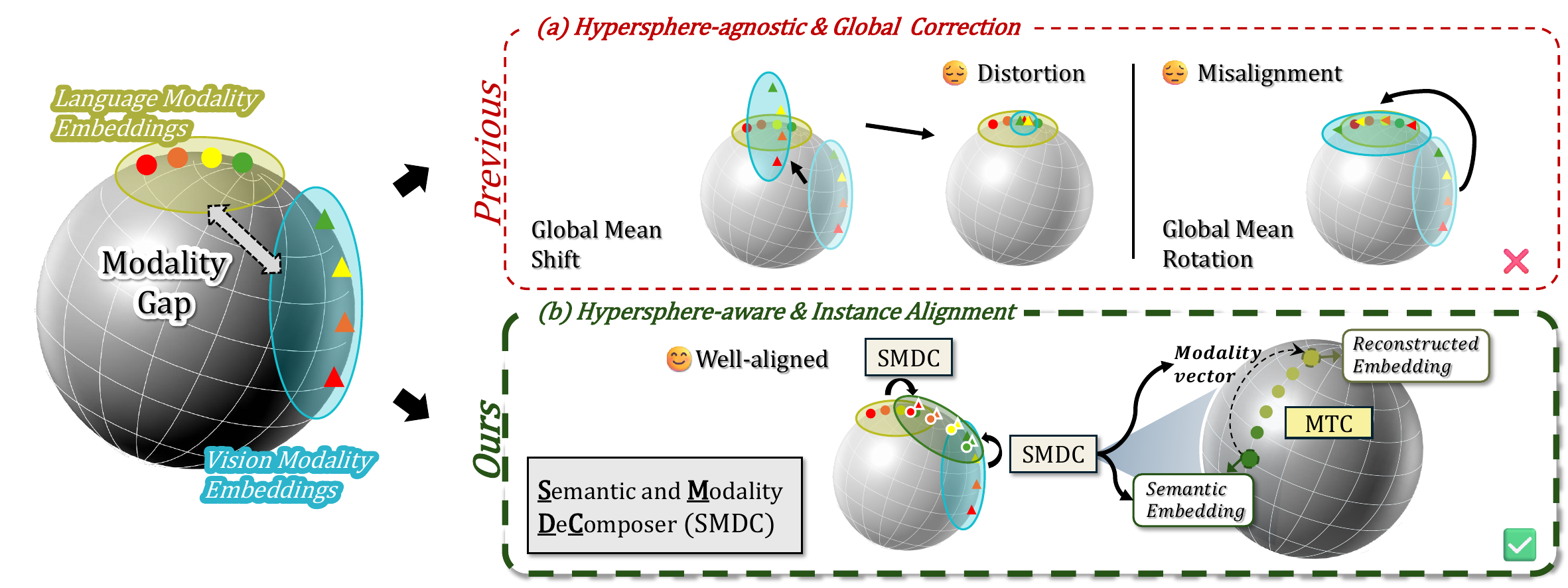}
    \captionof{figure}{\textbf{Instance-wise Hyperspherical Modality Decomposition with Our Proposed Method.}
Unlike global mean-shift~\cite{ModalityGap, zhang2024connect, I0T} or rotation-based correction, \textit{SMDC} decomposes each frozen embedding into a semantic component and an instance-specific modality vector, and reconstructs the original embedding through Multi-step Tangent-space Composition (\textit{MTC}).}
    \label{fig:teaser}
\end{strip}

\begin{abstract}
Vision--language encoders map images and text onto a unit hypersphere. Yet, their embeddings remain separated by a modality gap that harms cross-modal transfer. 
Existing calibration methods struggle with two geometric failure modes: Euclidean mean shifts can distort neighborhoods on the sphere, while a single global hyperspherical transform cannot resolve instance-specific misalignment.
To this end, we introduce \textbf{Semantic and Modality DeComposer (SMDC)}, a new instance-wise refinement for \emph{frozen} backbones that explicitly factorizes each embedding into a modality-invariant semantic direction and an instance-dependent modality bias vector.
Also we propose \textbf{Multi-step Tangent-space Composition (MTC)}, a novel reconstruction operator that accumulates the bias via a sequence of small tangent space updates, thereby tracking hyperspherical curvature and avoiding the projection error of one-step updates.
Without updating the backbone, SMDC generally improves cross-modal retrieval, classification, and COCO captioning, outperforming CLIP and prior global baselines, and also transfers to SigLIP2.
\end{abstract}

\begin{links}
    \link{Code}{https://github.com/komjii2/SMDC-AAAI27}
\end{links}

\section{Introduction}
\label{sec:intro}

\begin{figure*}[t]
\centering
\includegraphics[width=0.8\linewidth]{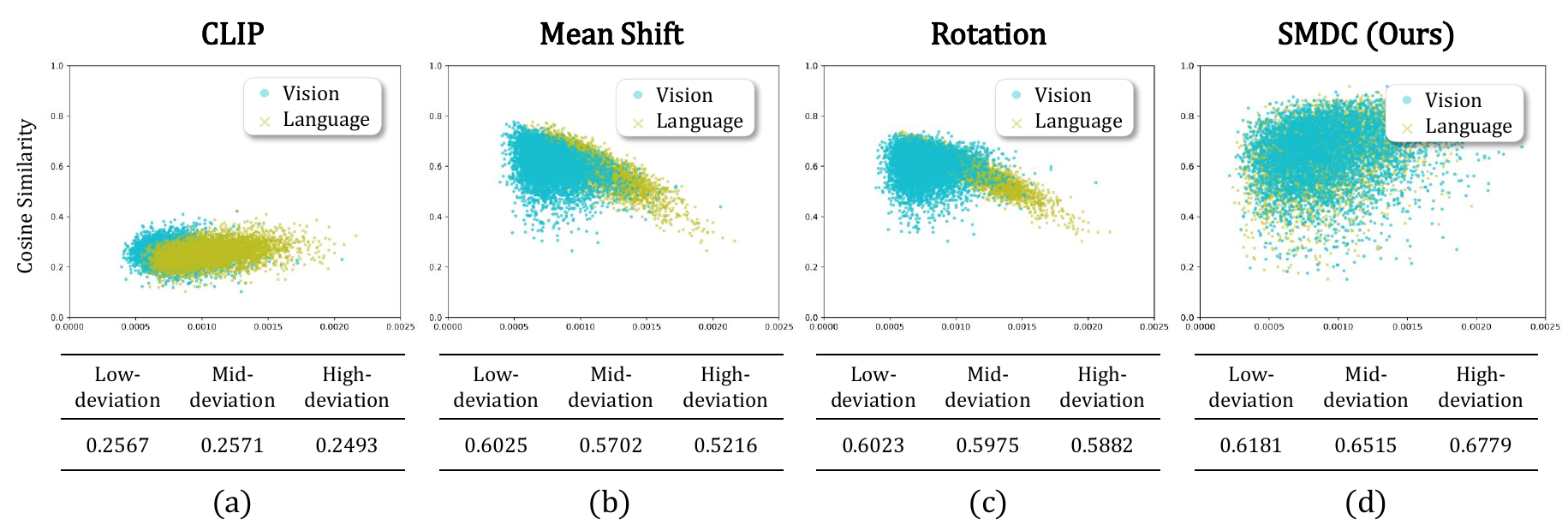}
\caption{\textbf{Limitations of Global Mean-Shift and Rotation.}
Paired image–text cosine similarity is reported as a function of the deviation $v(z)=\frac{1}{d}|z-\mu_r|_2^2$ from each modality mean. Results are averaged over low, middle, and high deviation quantiles (20\%/60\%/20\%). 
Both global mean shift~\cite{ModalityGap} and rotation~\cite{freenor2025steering} degrade for high-deviation samples, whereas our SMDC remains stable.}

\label{fig:problem_mean}
\end{figure*}

CLIP-like two-tower encoders~\cite{CLIP, tschannen2025siglip} map images and text onto a shared unit hypersphere and provide transferable representations for {various tasks, such as} retrieval~\cite{I0T}, classification~\cite{Zhou_CoOP, Zhou_CoCoOP}, and generation~\cite{mokady2021clipcap, zhang2024connect}.
Nevertheless, their image and text embeddings often occupy separate regions despite contrastive alignment, a phenomenon known as the modality gap~\cite{ModalityGap}, as shown in {Figs.~\ref{fig:teaser} and~\ref{fig:problem_mean}(a).} 
This separation can cause an embedding to be closer to an unrelated sample from the same modality than to its paired cross-modal counterpart~\cite{I0T}.

Existing correction methods~\cite{ModalityGap, zhang2024connect, I0T, freenor2025steering} predominantly apply a single global transformation to all samples.
Mean-shift methods~\cite{ModalityGap, zhang2024connect, I0T} use the same Euclidean offset estimated from modality centroids, ignoring both hyperspherical geometry and instance-level variation.
As shown in Fig.~\ref{fig:problem_mean}(b), their paired similarity decreases as the distance from the corresponding centroid increases, thereby disproportionately distorting high-deviation samples.
\djkim{Although} Rotation-based correction~\cite{freenor2025steering} preserves the spherical geometry, 
\djkim{this method} still applies a single rigid transformation.
\djkim{As a result, the Rotation-based method prevents}
adaptation to instance-specific modality discrepancies and producing similar deviation-dependent degradation in Fig.~\ref{fig:problem_mean}(c).
Additional qualitative cases are provided in the supplementary material.

To address both the geometric and instance-level limitations of global corrections, we propose the \emph{\textbf{S}emantic and \textbf{M}odality \textbf{D}e\textbf{C}omposer} (\textbf{SMDC}), illustrated in Fig.~\ref{fig:teaser}.
SMDC is based on two design principles.
First, rather than applying the same global shift or rotation to every sample, SMDC decomposes each frozen CLIP embedding into (i) a modality-invariant \emph{semantic embedding} that captures shared image--text content and (ii) an instance-specific \emph{modality bias vector} that captures modality-dependent variation.
This factorization is learned using lightweight modality-specific heads, together with semantic alignment and adversarial modality supervision that encourage shared information to remain in the semantic embedding and modality-discriminative information to be isolated in the bias vector.

Second, we address a key question in learning the decomposition: how should the original embedding be reconstructed from its semantic and modality components?
We interpret the semantic embedding as specifying a semantic location in the embedding space, while the modality vector represents the modality-dependent displacement required to recover the original embedding.
Accordingly, we learn the semantic embedding and modality vector such that their composition accurately reconstructs the original embedding, thereby geometrically anchoring the decomposition to the frozen embedding space.
However, direct Euclidean addition disregards the hyperspherical geometry, whereas applying the entire displacement through a single tangent-space update is unreliable because the tangent-space approximation is inherently local~\cite{chen2025curvature, doi:10.1137/04061101X}.
To address both limitations, we introduce \emph{\textbf{M}ulti-step \textbf{T}angent-space \textbf{C}omposition} (\textbf{MTC}), which reconstructs the original embedding through a sequence of small tangent-space updates.

Together, instance-wise modality-bias isolation and hypersphere-aware reconstruction produce semantic embeddings that close the modality gap without sacrificing cross-modal alignment.
As shown in Fig.~\ref{fig:problem_mean}(d), SMDC remains stable across deviation regimes, whereas global mean-shift and rotation increasingly reduce paired cosine similarity for high-deviation embeddings.
Empirically, SMDC delivers broad performance gains across eight datasets spanning cross-modal retrieval, image classification, and image captioning under diverse evaluation metrics.

Our contributions are summarized as follows:
\begin{itemize}[leftmargin=*, itemsep=2pt, topsep=2pt]
\item We introduce SMDC, an instance-wise decomposer for frozen CLIP-like embeddings that separates modality-invariant semantics from modality-specific bias without updating the backbone.
\item We propose MTC, a hypersphere-aware reconstruction operator that anchors the decomposition by composing the semantic and modality components through multi-step tangent-space updates.
\item We provide consistent overall gains across cross-modal retrieval, image classification, and image captioning, while reconstruction-fidelity analyses show that MTC preserves the geometry of the original embedding space.
\end{itemize}

\section{Related Works}
\label{sec:rw}

\noindent\textbf{Modality-gap Correction.}
Several studies have analyzed and corrected the modality gap in CLIP-like embedding spaces.
Most post-hoc calibration methods model the gap as a global distributional mismatch, using mean-based centering, standardization, or ranking-oriented corrections~\cite{zhang2024connect,I0T,li2025closing}.
Recent learning-based methods introduce distributional alignment objectives or modality-transfer modules, such as CS-Aligner, LCLgap, and SeMoBridge~\cite{yin2025distributional,grassucci2026closing,timmermann2025semobridge}.
BaryBind instead aligns modalities through a Wasserstein barycenter~\cite{tang2026binding}.
Other works attribute the gap to broader contrastive-learning effects, including alignment--uniformity trade-offs and information imbalance in image--caption data~\cite{fahim2024s,schrodi2024two,lai2024veclip,yamaguchi2025post}.
Beyond CLIP, recent analyses of SigLIP-family models reveal modality-dependent semantic structures~\cite{papadimitriou2025interpreting}, explain modality gaps under sigmoid contrastive loss~\cite{bangachev2025global}, and challenge existing interpretations of intra-modal misalignment~\cite{herzog2026reevaluating}.
The modality gap has also been linked to embedding-level robustness~\cite{chowers2026modality}.
In contrast, SMDC explicitly factorizes each frozen embedding into shared semantics and instance-dependent modality bias, rather than applying a global correction or modifying the pre-training procedure.


\noindent\textbf{Hyperspherical Geometry and Disentanglement.}
Since CLIP-like embeddings are normalized, their retrieval and transfer behavior is governed by angular neighborhoods on the unit hypersphere.
The alignment--uniformity perspective further suggests that both positive-pair alignment and the global distribution of normalized features are important for downstream representation quality~\cite{wang2020understanding}.
Accordingly, recent geometry-aware methods operate in tangent spaces, structured subspaces, or rotation-preserving transformations to respect the hyperspherical structure of vision-language representations~\cite{MATeR,oldfield2023parts,freenor2025steering}.
Classical disentanglement methods separate content from nuisance factors using generative decoders or bottlenecks~\cite{beta-VAE,kim2018disentangling,chen2016infogan,lample2017fader,qian2019autovc,speakeranonym}, but they are not designed to preserve the frozen CLIP embedding geometry.
Unlike prior calibration, adaptation, or decoder-based disentanglement approaches, SMDC performs per-sample geometric decomposition directly in the frozen hyperspherical embedding space and reconstructs embeddings through manifold-consistent composition.

\noindent\textbf{Efficient VLM adaptation.}
A related line adapts frozen VLMs with prompt learning, lightweight adapters, cache-based adaptation, or test-time prompt tuning~\cite{Zhou_CoOP,Zhou_CoCoOP,gao2024clip,zhang2021tip,TPT}.
These methods primarily optimize downstream accuracy through task-specific feature or prompt adjustment, whereas SMDC targets the representation geometry itself by removing modality-specific bias while preserving the original embedding structure.

\section{Method}
\label{sec:method}
\begin{figure*}
    \centering
    \includegraphics[width=0.8\linewidth]{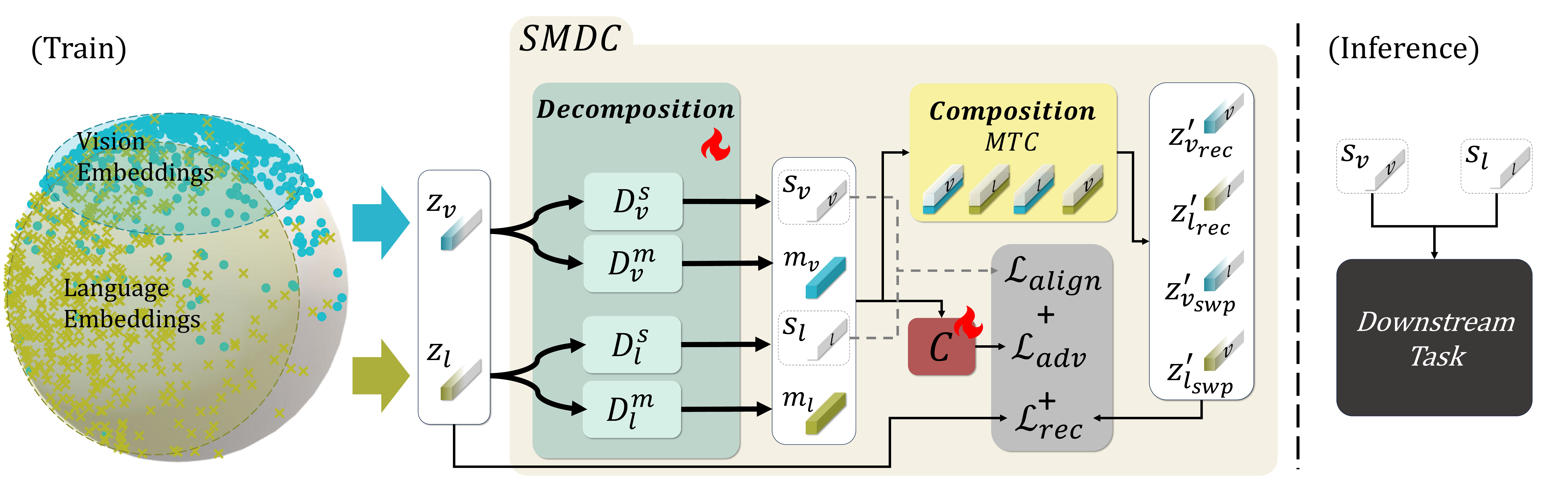}
    \caption{\textbf{Overview of SMDC}.
SMDC decomposes frozen vision and language embeddings into semantic embeddings $(s_v, s_l)$ and modality vectors $(m_v, m_l)$. The semantic embeddings are aligned across modalities, while the modality vectors preserve modality-specific information. During training, MTC reconstructs the original and modality-swapped embeddings to provide geometry-aware regularization. During inference, the semantic embeddings are used as inputs to downstream tasks.
}
    \label{fig:method}
\end{figure*}

Given a frozen vision--language encoder, such as CLIP~\cite{CLIP} or SigLIP2~\cite{tschannen2025siglip}, our \textbf{S}emantic and \textbf{M}odality \textbf{D}e\textbf{C}omposer (\textbf{SMDC}) factorizes each embedding into a modality-invariant semantic embedding $s$ and an instance-specific modality vector $m$.
The semantic embeddings are aligned across modalities, while modality-specific information is isolated in the modality vectors.
SMDC then reconstructs the original embedding via Multi-step Tangent-space Composition (\textbf{MTC}), which serves as a geometric anchor, preserving compatibility with the frozen hyperspherical embedding space.
An overview is shown in Fig.~\ref{fig:method}.

\subsection{Decomposition}
\label{sec:method-dec}




During training, our framework takes paired vision and language embeddings from a frozen vision--language encoder, denoted by $z_v \in \mathbb{S}^{d-1} \subset \mathbb{R}^d$ and $z_l \in \mathbb{S}^{d-1} \subset \mathbb{R}^d$, respectively.
Here, $\mathbb{S}^{d-1}$ denotes the unit hypersphere in $\mathbb{R}^d$, reflecting $\ell_2$-normalized embeddings (i.e., $\|z_v\|_2=\|z_l\|_2=1$).
Given these inputs, our decomposer produces modality-invariant semantic embeddings $(s_v,s_l)$ and their corresponding modality-specific bias vectors $(m_v,m_l)$.

We use modality-specific heads because vision and language embeddings exhibit different bias statistics, as verified in the supplementary material. 
Concretely, for each modality $i \in \{v, l\}$, we define a decomposer $D_i=\{D_i^s, D_i^m\}$ consisting of a semantic extractor and a modality-bias extractor: $s_i = D^s_i(z_i), m_i = D^m_i(z_i)$.
We parameterize the semantic extractor $D_i^s$ as a shallow three-layer MLP, providing sufficient nonlinearity to suppress modality-specific cues while retaining discriminative semantic structure.
In contrast, we parameterize the bias extractor $D_i^m$ as a single linear layer, motivated by the empirical observation that modality bias behaves largely as a directional offset in the embedding space and can be captured efficiently without additional depth.

Together, this asymmetric but lightweight design provides nonlinear capacity for semantic extraction while limiting the need for additional parameters and computation.
We do not impose explicit orthonormal or norm-preserving constraints on these heads, as compatibility with the original hyperspherical space is enforced through MTC-based reconstruction.
Experiments in the supplementary material further validate this architectural choice against stricter hypersphere-aware alternatives.

\subsection{Composition}
\label{sec:method-com}

\begin{figure}
    \centering
    \includegraphics[width=1\linewidth]{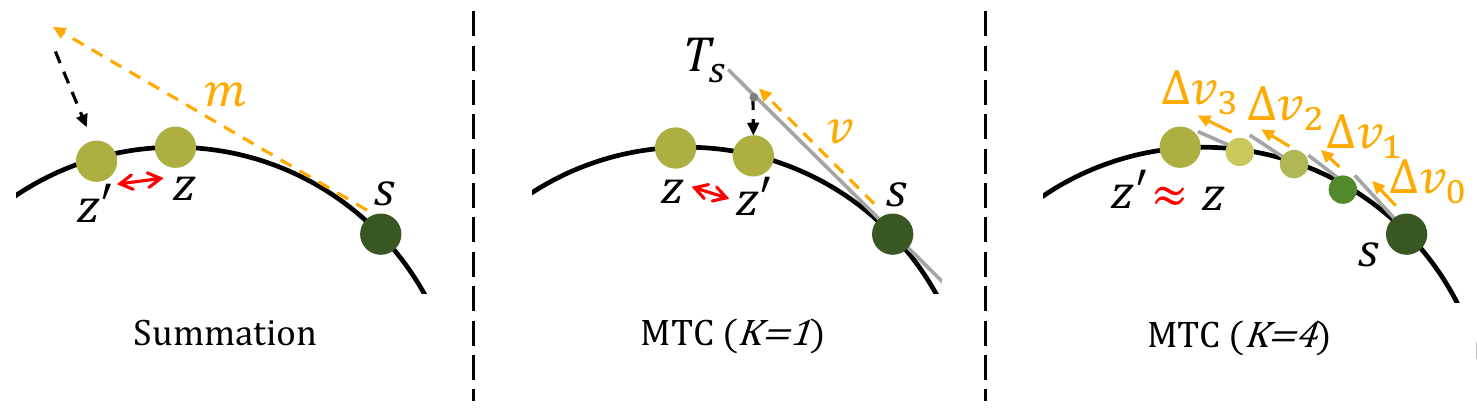}
    \caption{\textbf{Comparison of Composition Operators.}
    Normalized summation ignores tangent geometry, while a one-step update uses only the initial tangent space. MTC repeatedly reprojects $m$ and updates the point along the hypersphere.}
    \label{fig:mtc}
\end{figure}

As shown in Fig.~\ref{fig:mtc}, a naive reconstruction that
adds
the decomposed factors in the ambient Euclidean space,
e.g., $z'=\frac{s+m}{\|s+m\|_2}$
does not explicitly respect the hyperspherical geometry of
CLIP-like embeddings.
This is problematic because downstream retrieval and transfer
rely on angular neighborhoods in the normalized embedding space;
even if the reconstructed vector is re-normalized, the intermediate
Euclidean update might distort the local neighborhood structure on the sphere.
A natural alternative is therefore to compose $s$ and $m$ through
a tangent-space operation, following prior geometry-aware
treatments of CLIP representations
~\cite{oldfield2023parts, MATeR}.
However, a single tangent update computes the valid tangent
direction only at the initial semantic embedding.
As the embedding moves along the hypersphere, its tangent space
changes, and the initially projected direction is no longer
necessarily tangent to the newly updated point.

To account for this position-dependent geometry, we propose
\textbf{M}ulti-step \textbf{T}angent space
\textbf{C}omposition (\textbf{MTC}).
Rather than applying one large update computed at the initial
point, MTC performs a sequence of $K$ smaller geodesic updates,
recomputing the valid tangent direction at every step
~\cite{hairer2006geometric, boumal2023intromanifolds}.
Given a semantic base
$s\in\mathbb{S}^{d-1}\subset\mathbb{R}^d$
and a modality bias
$m\in\mathbb{R}^d$, we initialize $x_0=s$.
At each step $k$, the fixed modality bias $m$ is projected onto
the tangent space at the current iterate $x_k$.

We define the tangent projection at
$x\in\mathbb{S}^{d-1}\subset\mathbb{R}^d$
for a vector $y\in\mathbb{R}^d$ as
\begin{equation}
\label{eq:tangent-proj}
\mathrm{Proj}_{T_x}(y)
=
y-(x^\top y)x,
\end{equation}
where $T_x\mathbb{S}^{d-1}
:=
\left\{
v\in\mathbb{R}^d
\mid
x^\top v=0
\right\}$
denotes the tangent space of the hypersphere at $x$.

Accordingly, at step $k$, MTC computes
\begin{equation}
\label{eq:mtc-direction}
v_k
=
\mathrm{Proj}_{T_{x_k}}(m)
=
m-(x_k^\top m)x_k.
\end{equation}
By construction, $x_k^\top v_k=0$, and therefore
$v_k\in T_{x_k}\mathbb{S}^{d-1}$ is a valid local update
direction.
Importantly, although the modality bias $m$ remains fixed during
composition, its tangent projection $v_k$ generally changes with
$x_k$.

Given a tangent vector
$v\in T_x\mathbb{S}^{d-1}$, the exponential map on the unit
hypersphere is given by
\begin{equation}
\label{eq:expmap-sphere}
\mathrm{Exp}_x(v)
=
\cos(\|v\|_2)x
+
\sin(\|v\|_2)
\frac{v}{\|v\|_2}.
\end{equation}

Using the constant scalar step size
$\Delta:=1/K$, MTC updates the current point as
\begin{equation}
\label{eq:mtc-update}
x_{k+1}
=
\mathrm{Exp}_{x_k}
\left(
\Delta v_k
\right),
\qquad
k=0,\ldots,K-1.
\end{equation}
Because $v_k$ is recomputed after every update, both the
tangent-space projection and the exponential-map operation are
repeated at each step.
The final composed embedding is defined as
\begin{equation}
\label{eq:mtc-final}
z'
:=
\mathrm{MTC}(s,m,K)
:=
x_K
\in
\mathbb{S}^{d-1}.
\end{equation}

By repeatedly adapting the tangent direction to the current position, MTC provides a more faithful composition of the semantic and modality vectors, which in turn regularizes the learned semantic embeddings, as validated in experiments.




\subsection{Objective Function}
\label{sec:method-obj}

We optimize SMDC with semantic alignment, adversarial modality separation, and geometry-aware reconstruction:
\begin{equation}
    \mathcal{L}_{total} = \mathcal{L}_{align} + \mathcal{L}_{adv} + \mathcal{L}_{rec}.
\end{equation}

\noindent\textbf{Alignment Loss.}
The fundamental goal of the shared semantic components ($s_v$, $s_l$) is to capture modality-invariant concepts. To this end, we employ the InfoNCE loss to explicitly align $s_v$ and $s_l$:
\begin{equation}
    \mathcal{L}_{align} = \mathcal{L}_{\text{InfoNCE}}(s_v, s_l).
\end{equation}

\noindent\textbf{Adversarial Loss.}
Conversely, the modality vectors $(m_v,m_l)$ should retain
modality-specific cues, whereas the semantic embeddings $(s_v,s_l)$
should be modality-invariant.
Let $\theta_m$, $\theta_s$, and $\phi$ denote the parameters of
the modality extractors, semantic extractors, and binary modality
classifier $C_{\phi}$, respectively.
Given the modality label $y_i$ for $i\in\{v,l\}$, we formulate
the following adversarial objective:
\begin{equation}
\label{eq:adv}
\begin{aligned}
\min_{\theta_m,\phi}\max_{\theta_s}
\ \mathcal{L}_{\mathrm{adv}}
&=
\mathbb{E}_{i\in\{v,l\}}
\left[
\mathcal{L}_{\mathrm{CE}}
\big(C_{\phi}(m_i),y_i\big)
\right] \\
&\quad+
\lambda
\mathbb{E}_{i\in\{v,l\}}
\left[
\mathcal{L}_{\mathrm{CE}}
\big(C_{\phi}(s_i),y_i\big)
\right],
\end{aligned}
\end{equation}
where we set $\lambda=0.001$.
Under this objective, the classifier minimizes the classification
error for both factors, while the modality extractor minimizes the
first term to retain modality-discriminative information.
In contrast, the semantic extractor maximizes the second term,
thereby suppressing modality-discriminative cues in the semantic
embedding.

We implement this min--max optimization using a Gradient Reversal
Layer (GRL) between the semantic extractor and the modality
classifier. The GRL acts as the identity function during the forward
pass but reverses the gradient propagated to the semantic extractor
during backpropagation. Accordingly, the optimization can be
implemented without explicit alternating updates.

\noindent\textbf{Reconstruction Constraint.}
Using MTC as a geometry-aware composition operator, we reconstruct each original embedding from its semantic and modality vectors:
$z'_{\mathrm{rec},v}=\mathrm{MTC}(s_v,m_v,K)$ and $z'_{\mathrm{rec},l}=\mathrm{MTC}(s_l,m_l,K)$.
Because $s_v$ and $s_l$ are explicitly optimized to encode the same underlying semantics across modalities, they should be interchangeable up to modality bias.
To enforce this property, we introduce a \emph{cross-modal swap} constraint by exchanging the semantic embeddings while keeping the modality biases fixed:
$z'_{\mathrm{swp},v}=\mathrm{MTC}(s_l,m_v,K)$ and $z'_{\mathrm{swp},l}=\mathrm{MTC}(s_v,m_l,K)$.
We then enforce both the within-modality reconstruction and the cross-modal swap consistency using an angular loss (Ang) objective:

\begin{equation}
\begin{aligned}
\mathcal{L}_{rec}
&=
\text{Ang}(z'_{rec_v}, z_v)
+
\text{Ang}(z'_{rec_l}, z_l) \\
&\quad
+
\text{Ang}(z'_{swp_v}, z_v)
+
\text{Ang}(z'_{swp_l}, z_l).
\end{aligned}
\end{equation}
Because this reconstruction is performed on the hypersphere rather than in the ambient Euclidean space, $\mathcal{L}_{rec}$ directly regularizes the semantic embedding to preserve the angular neighborhood structure of the frozen encoder.

\section{Experiments}
\label{sec:exp}
\subsection{Experimental Setup}

\noindent\textbf{Datasets and Protocol.}
For cross-modal retrieval, we evaluate on COCO~\cite{coco} and Flickr30k~\cite{flickr} under the 1:1 image-text pairing protocol~\cite{ModalityGap}.
For image captioning, we use COCO, and for image classification, we evaluate on CIFAR-10/100~\cite{cifar}, MNIST~\cite{LeCun2010MNIST}, CUB-200~\cite{wah2011caltech}, Stanford Dogs~\cite{KhoslaYaoJayadevaprakashFeiFei_FGVC2011}, and ImageNet~\cite{NIPS2012_c399862d}.

\noindent\textbf{Evaluation Metrics.}
We evaluate both modality-gap reduction and downstream utility.
For modality-gap analysis, we report the $L_2$ distance between modality centers (L2M), Relative Modality Gap (RMG)~\cite{schrodi2024two}, and paired cosine similarity (Cos).
For downstream evaluation, we report Recall@1/5 for cross-modal retrieval, Top-1 accuracy for linear-probing classification, and standard captioning metrics, including BLEU@4~\cite{papineni2002bleu}, METEOR~\cite{banerjee2005meteor}, ROUGE-L~\cite{lin2004rouge}, CIDEr~\cite{vedantam2015cider}, and SPICE~\cite{anderson2016spice}.
Further implementation details and ablation studies on SMDC’s network architecture and loss design are provided in the supplementary material.

\begin{table*}[tb]
\centering
\setlength{\tabcolsep}{2.5pt}
\renewcommand{\arraystretch}{0.95}
\begin{tabular}{l | rrrrrrr | rrrrrrr}
\toprule
& \multicolumn{7}{c|}{\textbf{COCO}}
& \multicolumn{7}{c}{\textbf{Flickr30k}} \\

\cmidrule{2-15}

 \multirow{2}{*}{\textbf{Method}}
&\multicolumn{1}{c}{\multirow{2}{*}{Cos}} & \multicolumn{1}{c}{\multirow{2}{*}{L2M$\downarrow$}} & \multicolumn{1}{c}{\multirow{2}{*}{RMG$\downarrow$}} & \multicolumn{1}{c}{I2T} & \multicolumn{1}{c}{I2T} & \multicolumn{1}{c}{T2I} & \multicolumn{1}{c|}{T2I} & \multicolumn{1}{c}{\multirow{2}{*}{Cos}} & \multicolumn{1}{c}{\multirow{2}{*}{L2M$\downarrow$}} & \multicolumn{1}{c}{\multirow{2}{*}{RMG$\downarrow$}} & \multicolumn{1}{c}{I2T} & \multicolumn{1}{c}{I2T} & \multicolumn{1}{c}{T2I} & \multicolumn{1}{c}{T2I} \\
 &  & & & \multicolumn{1}{c}{R@1} & \multicolumn{1}{c}{R@5} & \multicolumn{1}{c}{R@1} & \multicolumn{1}{c|}{R@5} &  & & & \multicolumn{1}{c}{R@1} & \multicolumn{1}{c}{R@5} & \multicolumn{1}{c}{R@1} & \multicolumn{1}{c}{R@5}  \\
\midrule
CLIP  
&  0.255  &  0.821  &  0.563  &\underline{38.20} & \underline{62.40} & \underline{34.68} & \underline{59.34} &  0.278  &  0.767  &  0.543  &  \underline{77.02}  &  \underline{94.18}  &  74.95  &  93.10 \\
\arrayrulecolor{gray!60}

\midrule

- $MG_{Shift}$          &  0.565  &  0.060  &  0.412  &  15.18  &  33.50  &  22.16  &  40.94  &  0.515  &  0.211  &  0.422  &  33.23  &  56.31  &  54.14  &  78.90 \\

\midrule
- $MG_{Mid}$        &  0.514  &  0.057  &  0.413  &  20.10  &  42.72  &  25.30  &  46.12  &  0.493  &  0.202  &  0.421  &  45.36  &  71.70  &  61.83  &  85.21 \\

\midrule
- $C^3$           &  0.300  &   \underline{0.030} & \underline{0.411} & 35.02 & 59.64 & 33.50 & 58.64  &  0.299 & 0.181 & 0.416 & 71.50 & 92.41 & \underline{75.84} & \underline{93.89} \\

\midrule
- $I0T_{Post}$       &  0.300  &  \underline{0.030}  &  \underline{0.411}  &  35.06  &  59.62  &  33.46  &  58.56  &  0.299  &  0.181  &  0.416  &  71.40  &  92.41  &  \underline{75.84}  &  \underline{93.89} \\

\midrule
- $I0T_{Async}$     &  0.297  &  \textbf{0.014}  &  0.412  &  35.68  &  59.30  &  32.80  &  56.80  &  0.294  &  \textbf{0.011}  &  \underline{0.413}  &  72.58  &  92.31  &  74.75  &  92.11 \\

\midrule
- $MR$     &  \underline{0.594}  &  0.357  &  0.462  &   4.40  &  13.08  &   9.18  &  20.34  &  \underline{0.531}  &  0.436  &  0.476  &  12.03  &  26.04  &  17.16  &  33.23 \\
\midrule
\rowcolor{cyan!10}
&  \textbf{0.647}
&  0.095  
&  \textbf{0.262}  
&  \textbf{43.54}  
&  \textbf{72.93}  
&  \textbf{44.13}  
&  \textbf{72.68}  
&  \textbf{0.633}  
&  \underline{0.077}  
&  \textbf{0.269}  
&  \textbf{81.02}  
&  \textbf{95.92}  
&  \textbf{81.28}  
&  \textbf{96.53} \\
\rowcolor{cyan!10}
 \multirow{-2}{*}{- SMDC}          
&  \small $\pm$ 0.002
&  \small $\pm$ 0.003  
&  \small $\pm$ 0.002
&  \small $\pm$ 0.19
&  \small $\pm$ 0.21
&  \small $\pm$ 0.14  
&  \small $\pm$ 0.17
&  \small $\pm$ 0.001  
&  \small $\pm$ 0.004
&  \small $\pm$ 0.000  
&  \small $\pm$ 0.50 
&  \small $\pm$ 0.25  
&  \small $\pm$ 0.24  
&  \small $\pm$ 0.26 \\

\arrayrulecolor{black}
\midrule

SigLIP2 & \underline{0.151}  &  \underline{1.058}  &  \underline{0.647}  &  \underline{45.50}  &  \underline{71.90}  &  \underline{46.50}  &  \underline{72.18}  &  \underline{0.165}  &  \underline{1.007}  &  \underline{0.624}  &  \textbf{81.76}  &  \textbf{95.46}  &  \underline{81.76}  &  \underline{95.17} \\
\arrayrulecolor{gray!60}

\midrule
\rowcolor{cyan!10}
&  \textbf{0.639}  
&  \textbf{0.132}  
&  \textbf{0.267}  
&  \textbf{48.07}  
&  \textbf{76.02}  
&  \textbf{47.95}  
&  \textbf{75.38}  
&  \underline{0.633}  
&  \textbf{0.070}  
&  \textbf{0.267}  
&  \underline{81.02}  
&  \underline{95.42}  
&  \textbf{82.45}  
&  \textbf{95.48} \\
\rowcolor{cyan!10}
\multirow{-2}{*}{- SMDC}
&  \small $\pm$ 0.002 
&  \small $\pm$ 0.004
&  \small $\pm$ 0.002
&  \small $\pm$ 0.15
&  \small $\pm$ 0.16
&  \small $\pm$ 0.16
&  \small $\pm$ 0.14
&  \small $\pm$ 0.000
&  \small $\pm$ 0.004
&  \small $\pm$ 0.004
&  \small $\pm$ 0.31
&  \small $\pm$ 0.19
&  \small $\pm$ 0.39
&  \small $\pm$ 0.25 \\

\arrayrulecolor{black}

\bottomrule

\end{tabular}
\caption{\textbf{Comparison on Cross-modal Retrieval Datasets.}
Best in \textbf{bold}, second-best \underline{underlined}.
SMDC uses the decomposed semantic embeddings $s$, results are mean$\pm$std over 5 seeds (42--46).}
\label{tab:main_table}
\end{table*}

\begin{table}[tb]
\centering

\setlength{\tabcolsep}{1pt}        
\renewcommand{\arraystretch}{0.95} 
\small

\begin{tabular}{l | r r r r r r}
\toprule
\multicolumn{1}{c|}{\textbf{Method}} & \multicolumn{1}{c}{\textbf{Cifar10}} & \multicolumn{1}{c}{\textbf{Cifar100}} & \multicolumn{1}{c}{\textbf{MNIST}} & \multicolumn{1}{c}{\textbf{CUB}} & \multicolumn{1}{c}{\textbf{SDogs}} & \multicolumn{1}{c}{\textbf{ImageNet}}\\
\midrule
CLIP                   & 96.92 & 81.17 & 89.17 &  69.90 & 75.64 & 83.35 \\
\arrayrulecolor{gray!60}
\midrule
- $MG_{Shift}$  & 96.86 & 81.10 & 89.16 &  70.69 & 75.91  &83.26\\
\midrule
- $MG_{Mid}$    & 96.94 & 81.28 & 90.34 &  71.57 & 76.05 &83.35\\
\midrule
- $I0T_{Post}$          & \underline{97.01} & \underline{81.90} & \underline{95.30} &  \underline{74.68} & \underline{78.25} & \underline{83.38}\\
\midrule
- $I0T_{Async}$         & 96.95 & 81.79 & 95.04 &  74.01 & 77.26 &83.36\\
\midrule
- $MR$ & 96.68 & 79.97 & 80.65 & 66.26 & 74.15  & 82.43\\
\midrule
\rowcolor{cyan!10}
& \textbf{98.31} 
& \textbf{87.43} 
& \textbf{99.02} 
& \textbf{80.77} 
& \textbf{83.06} 
& \textbf{83.49}\\
\rowcolor{cyan!10}
\multirow{-2}{*}{- SMDC} 
&  \small $\pm$ 0.25
&  \small $\pm$ 0.62
&  \small $\pm$ 0.07
&  \small $\pm$ 0.42
&  \small $\pm$ 0.40
&  \small $\pm$ 0.15\\
\arrayrulecolor{black}
\midrule
SigLip2 
& \underline{94.66} 
& \underline{77.54} 
& \underline{93.80} 
&  \underline{59.23} 
& \underline{77.52}  
& \underline{83.38}\\
\arrayrulecolor{gray!60}
\midrule
\rowcolor{cyan!10}
& \textbf{96.92} 
& \textbf{84.08} 
& \textbf{99.10} 
& \textbf{68.01} 
& \textbf{81.53}  
& \textbf{84.20}\\
\rowcolor{cyan!10}
\multirow{-2}{*}{- SMDC}
&  \small $\pm$ 0.09
&  \small $\pm$ 0.67
&  \small $\pm$ 0.05
&  \small $\pm$ 0.38
&  \small $\pm$ 0.26
&  \small $\pm$ 0.13\\

\arrayrulecolor{black}
\bottomrule
\end{tabular}
\caption{\textbf{Comparison on Image Classification Datasets.} Our method consistently improves performance across all classification datasets and backbones.
}
\label{tab:main_table_cls}

\end{table}

\begin{table}[tb]
\centering

\setlength{\tabcolsep}{6pt}      
\renewcommand{\arraystretch}{0.95} 
\small

\resizebox{1.0 \linewidth}{!}{ 
\begin{tabular}{l | c | c c c c c}
\toprule
\multicolumn{1}{c|}{\textbf{Method}} & \multicolumn{1}{c|}{\textbf{Back.}} & \textbf{B@4} & \textbf{M} & \textbf{R} & \textbf{C} & \textbf{S} \\
\midrule
CLIPCap & CLIP & 31.9 & 27.1 & 55.1 & 110.0 & 20.2\\
\arrayrulecolor{gray!60}
\midrule
- $MG_{Shift}$    & CLIP  &33.1	&28.3	&55.9	&113.7	&21.1\\
\midrule
- $MG_{Mid}$    & CLIP  &33.2	&28.4	&55.9	&113.9	&21.1\\
\midrule
- $C^3$    & CLIP  &17.1	&18.4	&42.3	&50.4	&10.8\\
\midrule
- $I0T_{Post}$    & CLIP  	&33.2	&28.4	&56.0	&113.9	&\underline{21.2}\\
\midrule
- $I0T_{Async}$    & CLIP  	&33.2	&28.4	&55.9	&113.7	&\underline{21.2}\\
\midrule
- $MR$    & CLIP  &\underline{33.5}	&\underline{28.5}	&\underline{56.2}	&\underline{114.3}	&\underline{21.2}\\
\midrule
\rowcolor{cyan!10}
 &
 & \textbf{33.6} 
 & \textbf{28.6} 
 & \textbf{56.4} 
 & \textbf{114.6} 
 & \textbf{21.3} \\
\rowcolor{cyan!10}
\multirow{-2}{*}{- SMDC}  
& \multirow{-2}{*}{CLIP} 
& \small $\pm$ 0.1
& \small $\pm$ 0.0
& \small $\pm$ 0.1
& \small $\pm$ 0.3
& \small $\pm$ 0.1\\
\arrayrulecolor{black}
\midrule
CLIPCap & SigLIP2 & \underline{21.5} & \underline{20.9} & \underline{46.4} & \underline{63.6} & \underline{13.2} \\
\arrayrulecolor{gray!60}
\midrule
\rowcolor{cyan!10}
& 
& \textbf{32.8} 
& \textbf{28.2} 
& \textbf{55.8} 
& \textbf{112.4} 
& \textbf{21.1}\\
\rowcolor{cyan!10}
\multirow{-2}{*}{- SMDC}  
& \multirow{-2}{*}{SigLIP2} 
& \small $\pm$ 0.2
& \small $\pm$ 0.1
& \small $\pm$ 0.1
& \small $\pm$ 0.7
& \small $\pm$ 0.1\\
\arrayrulecolor{black}
\bottomrule
\end{tabular}
} 
\caption{\textbf{Comparison on Image Captioning Dataset.} 
Our method consistently improves performance across all captioning metrics and backbones (Back.).
}
\label{tab:main_table_cap}

\end{table}

\subsection{Comparison with Prior Methods}

\label{exp:comparison_with_other_methods}
The baselines considered in this study primarily address the modality gap by applying global mean shifting~\cite{ModalityGap, zhang2024connect} or rotation~\cite{freenor2025steering} in the embedding space. Except for $I0T_{\text{Async}}$~\cite{I0T}, these approaches are reported as \emph{fixed} post-hoc corrections, i.e., they introduce no additional trainable parameters and are directly applied to downstream tasks after computing the correction. 

The methods compared in all tables are applied to the embeddings of CLIP and SigLIP2. Specifically, we evaluate $MG$~\cite{ModalityGap}, $C^3$~\cite{zhang2024connect}, $I0T$~\cite{I0T}, and Mean Rotation ($MR$) as post-hoc corrections on top of these pretrained embeddings. 
For SMDC, we use the decomposed semantic embedding $s$ for retrieval, classification, and captioning evaluations.
The full version of Tab.~\ref{tab:main_table}, \ref{tab:main_table_cls} and \ref{tab:main_table_cap} is provided in the supplementary material.

Our \textbf{SMDC} broadly improves performance on both CLIP and SigLIP2 across cross-modal retrieval (Tab.~\ref{tab:main_table}), image classification (Tab.~\ref{tab:main_table_cls}), and image captioning, where CLIPCap~\cite{mokady2021clipcap} with CLIP as the image encoder is used as the captioning baseline (Tab.~\ref{tab:main_table_cap}), while simultaneously reducing modality separability in the resulting semantic embeddings.
Additional cross-dataset experiments, where the head is trained and evaluated on different datasets, are provided in the supplementary material.

\subsection{Ablation of Training Objectives}
\label{exp:ablation}

In Tab.~\ref{tab:loss_ablation}, removing the adversarial term yields little improvement in modality-gap metrics (e.g., L2M and RMG), indicating that a modality classifier alone does not prevent modality information from leaking into the semantic embedding. In contrast, the adversarial objective explicitly suppresses modality-discriminative cues in the semantic embedding.

Removing the reconstruction and swap losses can still improve retrieval with $s$, but the decomposition is no longer anchored to the original embedding geometry. This drift is reflected in degraded retrieval performance when using the reconstructed embedding $z'$, confirming that reconstruction and swap constraints are necessary to maintain the decomposition's fidelity to the source space.

\begin{table}[t]
\centering
\setlength{\tabcolsep}{7pt}
\renewcommand{\arraystretch}{1}

\begin{adjustbox}{max width=1.0\columnwidth}
\begin{tabular}{ccc|ccccc}
\toprule
\textbf{$\mathcal{L}_{align}$} &
\textbf{$\mathcal{L}_{adv}$} &
\textbf{$\mathcal{L}_{rec}$} &
Cos &
L2M &
RMG &
\shortstack{$s \rightarrow s$\\Sum R} &
\shortstack{$z' \rightarrow z$\\Sum R} \\
\midrule

\multicolumn{8}{c}{\textbf{COCO}} \\
\midrule

\multicolumn{3}{c|}{CLIP}
& 0.255
& 0.821
& 0.563
& 194.62
& -- \\

\arrayrulecolor{gray!60}
\midrule
\arrayrulecolor{black}

\cmark & &
& 0.637
& 0.187
& 0.270
& 222.66
& 0.01 \\

\cmark & \cmark &
& 0.640
& \underline{0.096}
& \underline{0.260}
& \underline{233.10}
& 3.52 \\

\cmark & & \cmark
& \underline{0.643}
& 0.155
& 0.267
& \textbf{233.48}
& \underline{194.92} \\

\midrule
\rowcolor{cyan!10}
\multicolumn{3}{c|}{SMDC (Ours)}
& \textbf{0.650}
& \textbf{0.093}
& \textbf{0.259}
& \underline{232.88}
& \textbf{194.88} \\

\addlinespace[4pt]
\multicolumn{8}{c}{\textbf{Flickr30k}} \\
\midrule

\multicolumn{3}{c|}{CLIP}
& 0.278
& 0.767
& 0.543
& 339.25
& -- \\

\arrayrulecolor{gray!60}
\midrule
\arrayrulecolor{black}

\cmark & &
& 0.630
& 0.104
& 0.277
& 350.57
& 0.01 \\

\cmark & \cmark &
& \textbf{0.632}
& \textbf{0.067}
& \textbf{0.269}
& \underline{354.73}
& 37.08 \\

\cmark & & \cmark
& 0.631
& 0.081
& 0.270
& \underline{354.73}
& \underline{335.84} \\

\midrule
\rowcolor{cyan!10}
\multicolumn{3}{c|}{SMDC (Ours)}
& \textbf{0.632}
& \underline{0.070}
& \textbf{0.269}
& \textbf{354.83}
& \textbf{336.09} \\

\bottomrule
\end{tabular}
\end{adjustbox}
\caption{\textbf{Loss ablation on COCO and Flickr30k.}
Using all loss terms yields strong overall performance.
}
\label{tab:loss_ablation}
\end{table}

\subsection{Analysis of SMDC Components}

\noindent\textbf{Semantic--Modality Disentanglement.}
We assess modality invariance by training a linear image-versus-text classifier on the resulting embeddings. As shown in Tab.~\ref{tab:embedding_decomposition}, CLIP and SigLIP2 retain highly separable modality cues, whereas SMDC reduces classification accuracy to approximately chance level (50\%), indicating that s contains substantially less modality-specific information.
Further analyses of modality bias and the use of semantic embeddings, along with limitations and future directions, are provided in the supplementary material.

\begin{table}
\centering
\small
\setlength{\tabcolsep}{4pt}
\renewcommand{\arraystretch}{0.8}
\begin{tabular}{l | cc}
\toprule
\multicolumn{1}{c|}{\textbf{Method}} & \textbf{COCO} & \textbf{Flickr30k}\\
\midrule
CLIP     & 91.95 & 86.29 \\
- Mean Shift       & \textbf{50.00} & \textbf{50.00} \\
- $MR$    & 62.00 & 74.29 \\
\rowcolor{cyan!10}
- SMDC (Ours)              & \underline{52.46} & \textbf{50.00} \\
\midrule
SigLIP2  & 94.45 & 88.86 \\
\rowcolor{cyan!10}
- SMDC (Ours)              & \textbf{52.44} & \textbf{50.00} \\
\bottomrule
\end{tabular}
\caption{\textbf{Modality Disentanglement in Semantic Factor.} Lower accuracy indicates modality disentanglement.}
\label{tab:embedding_decomposition}
\end{table}

\begin{figure} [t]
    \centering
    \includegraphics[width=1\linewidth]{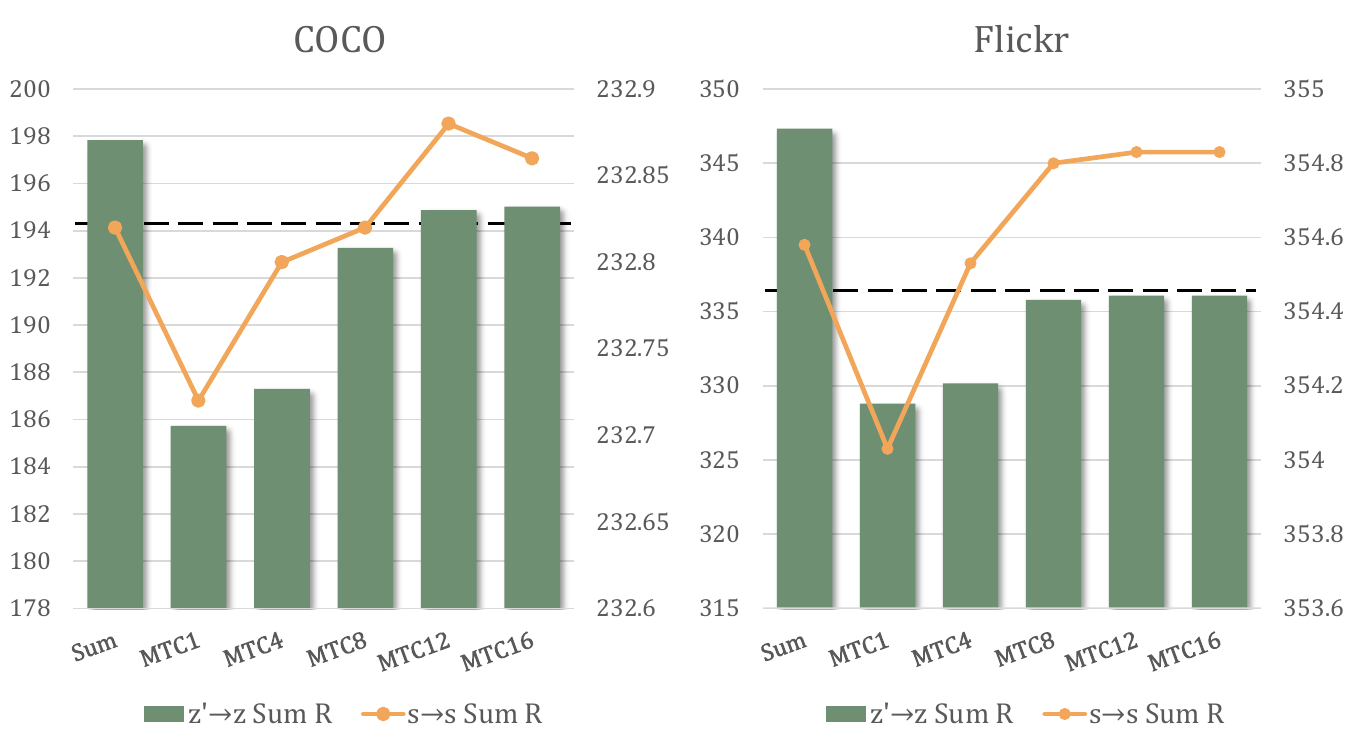}
    \caption{\textbf{Effect of MTC Step Count.}
The black dashed line denotes the original CLIP $z \rightarrow z$ SumR retrieval score. The left y-axis reports reconstruction-fidelity retrieval using composed embeddings $(z' \rightarrow z)$, while the right y-axis reports downstream retrieval using semantic embeddings $(s \rightarrow s)$. On the x-axis, Sum denotes normalized direct summation, 
and MTC-$K$ denotes MTC with $K$ tangent-space steps.}
    
    \label{fig:exp_mtc}
\end{figure}

\begin{table}[t]
  \centering
\setlength{\tabcolsep}{3pt}
  \begin{tabular}{l|ccccc}
    \toprule
    Method&Cosine Sim (Std.)&$q$=10&$q$=20&$q$=50&$q$=100\\
    \midrule
    	
w/o MTC&{0.972} (0.006)&{0.796}&{0.804}&{0.817}&{0.830}\\
MTC-1&0.947 (0.004)&0.682&0.703&0.723&0.737\\
MTC-12&\textbf{0.992} (0.005)&\textbf{0.877}&\textbf{0.882}&\textbf{0.886}&\textbf{0.886}\\
    \bottomrule
  \end{tabular}
  
    \caption{\textbf{Local Neighborhood Preservation via q-NN Consistency.} 
  $q$ denotes the q-NN neighborhood size. Results show that MTC preserves both individual embeddings and their local
neighborhood structure.}
  \label{KNN}
\end{table}
\noindent\textbf{Effect of the Number of MTC Steps.}
To isolate the role of hyperspherical composition, we compare MTC with normalized Euclidean summation, which directly combines the decomposed semantic and modality factors as
$z'=(s+m)/\|s+m\|_2$.
We then vary the number of MTC steps $K$ to determine whether repeatedly adapting the tangent direction to the current point improves the learned decomposition.

We report two complementary retrieval protocols.
The $s \rightarrow s$ protocol evaluates the downstream quality of the semantic embeddings used at inference time. In contrast, the $z' \rightarrow z$ protocol serves as a reconstruction-fidelity probe that measures how well the composed embeddings recover the retrieval structure of the original CLIP embeddings.
Thus, performance close to the original $z' \rightarrow z$ retrieval score indicates that the reconstruction objective anchors $s$ to the original hyperspherical embedding space rather than allowing it to drift into an arbitrary representation space.

As shown in Fig.~\ref{fig:exp_mtc}, multi-step tangent-space composition provides substantially higher reconstruction fidelity than normalized Euclidean summation and the single-step variant.
Moreover, improvements in $z' \rightarrow z$ are generally accompanied by stronger $s \rightarrow s$ retrieval on COCO and Flickr30k.
These results indicate that geometry-aware reconstruction not only recovers the original embedding structure but also regularizes the semantic factors into more reliable downstream representations.
We use $K=12$ in the main experiments, as it provides the best overall trade-off.

\noindent\textbf{MTC Geometry Preservation.}
The $z' \rightarrow z$ protocol evaluates whether MTC recovers the global retrieval behavior of the original embeddings, but it does not directly measure whether their local neighborhoods are preserved.
We therefore additionally evaluate pointwise reconstruction similarity and $q$-nearest-neighbor ($q$-NN) consistency between the original embeddings $z$ and reconstructed embeddings $z'$.

For each sample, let $\mathcal{N}_{q}^{z}(i)$ and
$\mathcal{N}_{q}^{z'}(i)$ denote its sets of $q$ nearest neighbors in the original and reconstructed embedding spaces, respectively.
We define $q$-NN consistency as the average fraction of shared neighbors:
$
\operatorname{NNCons}_{q}
=
\frac{1}{N}
\sum_{i=1}^{N}
\frac{
\left|
\mathcal{N}_{q}^{z}(i)
\cap
\mathcal{N}_{q}^{z'}(i)
\right|
}{q}.
$
A higher value indicates that reconstruction preserves the local angular neighborhood structure of the frozen CLIP space.
Unlike cosine similarity between each pair $(z_i,z'_i)$, which measures pointwise reconstruction fidelity, $q$-NN consistency examines whether the relative relationships among samples are retained.

As shown in Tab.~\ref{KNN}, MTC with $K=12$ increases the cosine similarity between $z$ and $z'$ from $0.972$ to $0.992$ and consistently improves neighborhood overlap across different values of $q$-NN.
For example, the $q$-NN consistency at $q=10$ increases from $0.796$ with normalized Euclidean reconstruction to $0.877$ with MTC.
These results directly verify that MTC preserves both individual embeddings and their local neighborhood structure more faithfully.

\begin{table}[th!]
  \centering
   \setlength{\tabcolsep}{4pt}

  \begin{tabular}{l|ccccc}
    \toprule
    MTC Steps  & K=1   & K=4 & K=8 & K=12 & K=16 \\
    \midrule
    Time (ms)  & 0.086 & 0.294 & 0.568 & 0.853 & 1.149 \\
    \bottomrule
  \end{tabular}
    \caption{\textbf{MTC Computational Overhead.} $K$ denotes MTC with $K$ tangent-space steps. MTC incurs only modest training-time overhead and adds no computational cost during inference.
}
  \label{MTC_time}
\end{table}
\noindent\textbf{MTC Computational Overhead.}
Finally, we evaluate the additional computation introduced by repeated tangent-space projection and exponential-map operations.
We vary $K$ under the same training configuration as the main experiments, using a batch size of 2,048.
MTC is used only to compute the reconstruction loss during training, while downstream inference uses the semantic embedding $s$ directly and therefore incurs no additional MTC cost.

As shown in Tab.~\ref{MTC_time}, the training overhead grows approximately linearly with $K$ and remains modest: MTC adds only $0.853$ ms per step at $K=12$ and $1.149$ ms at $K=16$ in our implementation.
Thus, the selected $K=12$ setting improves reconstruction fidelity and downstream representation quality with a small training-time overhead and no inference-time overhead.

\section{Conclusion}
\label{sec:conclusion}

We studied the modality gap in frozen vision-language embeddings through a geometric lens and showed that global mean-based corrections can trade alignment for neighborhood distortion. SMDC reframes calibration as per-instance factorization: a semantic direction meant to be modality-invariant and a modality bias vector, optimized with relational alignment and adversarial invariance. A central practical ingredient is MTC, which integrates the bias back onto the unit sphere using small geodesic updates, improving reconstruction faithfulness and stabilizing the learned semantics. Across retrieval, classification, and captioning the semantic embeddings deliver stronger transfer than the original features and than common post-hoc baselines, and the same recipe extends from CLIP to SigLIP2. We hope this work motivates geometry-aware post-training refinement as a standard tool for VLM representation analysis and reuse.

\subsubsection{Acknowledgments.}
This was partly supported by 
the Institute of Information \& Communications Technology Planning \& Evaluation (IITP) grant funded by the Korean government (MSIT) (No.RS-2020-II201373, Artificial Intelligence Graduate School Program(Hanyang University)) 
and
the Institute of Information \& Communications Technology Planning \& Evaluation (IITP) grant funded by the Korean government (MSIT) RS-2025-25422680, Metacognitive AGI Framework and its Applications).
and 
the Institute of Information \& Communications Technology Planning \& Evaluation (IITP)
grant funded by the Korean government(MSIT)
(No.RS-2025-02215122, Development and Demonstration of Lightweight AI Model for Smart Homes)

\bibliography{aaai2027}

@inproceedings{CLIP,
  title={Learning Transferable Visual Models From Natural Language Supervision},
  author={Alec Radford and Jong Wook Kim and Chris Hallacy and A. Ramesh and Gabriel Goh and Sandhini Agarwal and Girish Sastry and Amanda Askell and Pamela Mishkin and Jack Clark and Gretchen Krueger and Ilya Sutskever},
  booktitle={International Conference on Machine Learning},
  year={2021}
}

@inproceedings{ModalityGap,
  title={Mind the Gap: Understanding the Modality Gap in Multi-modal Contrastive Representation Learning},
  author={Weixin Liang and Yuhui Zhang and Yongchan Kwon and Serena Yeung and James Zou},
  booktitle={Advances in Neural Information Processing Systems},
  year={2022}
}

@article{mokady2021clipcap,
  title={ClipCap: CLIP Prefix for Image Captioning},
  author={Mokady, Ron and Hertz, Amir and Bermano, Amit H},
  journal={arXiv preprint arXiv:2111.09734},
  year={2021}
}

@inproceedings{freenor2025steering,
  title={Steering Embedding Models with Geometric Rotation: Mapping Semantic Relationships Across Languages and Models},
  author={Freenor, Michael and Alvarez, Lauren},
  booktitle={International Conference on Learning Representations},
  year={2026}
}

@inproceedings{I0T,
  title={I0T: Embedding Standardization Method Towards Zero Modality Gap},
  author={An, Na Min and Kim, Eunki and Thorne, James and Shim, Hyunjung},
  booktitle={Association for Computational Linguistics},
  year={2025}
}

@inproceedings{zhang2024connect,
  title={Connect, collapse, corrupt: Learning cross-modal tasks with uni-modal data},
  author={Zhang, Yuhui and Sui, Elaine and Yeung-Levy, Serena},
  booktitle={International Conference on Learning Representations},
  year={2024}
}

@article{chen2025curvature,
  title={Curvature of high-dimensional data},
  author={Chen, Jiayi and Jebelli, Mohammad Javad Latifi and Rockmore, Daniel N},
  journal={arXiv preprint arXiv:2511.02873},
  year={2025}
}

@inproceedings{oldfield2023parts,
  title={Parts of speech--grounded subspaces in vision-language models},
  author={Oldfield, James and Tzelepis, Christos and Panagakis, Yannis and Nicolaou, Mihalis and Patras, Ioannis},
  booktitle={Advances in Neural Information Processing Systems},
  year={2023}
}

@article{doi:10.1137/04061101X,
  title={The Scaling and Squaring Method for the Matrix Exponential Revisited},
  author={Higham, Nicholas J.},
  journal={SIAM Journal on Matrix Analysis and Applications},
  volume={26},
  number={4},
  pages={1179--1193},
  doi={10.1137/04061101X},
  year={2005}
}

@inproceedings{schrodi2024two,
  title={Two effects, one trigger: On the modality gap, object bias, and information imbalance in contrastive vision-language models},
  author={Schrodi, Simon and Hoffmann, David T and Argus, Max and Fischer, Volker and Brox, Thomas},
  booktitle={Advances in Neural Information Processing Systems},
  year={2024}
}

@article{li2025closing,
  title={Closing the modality gap for mixed modality search},
  author={Li, Binxu and Zhang, Yuhui and Wang, Xiaohan and Liang, Weixin and Schmidt, Ludwig and Yeung-Levy, Serena},
  journal={arXiv preprint arXiv:2507.19054},
  year={2025}
}

@inproceedings{yamaguchi2025post,
  title={Post-pre-training for modality alignment in vision-language foundation models},
  author={Yamaguchi, Shin'ya and Feng, Dewei and Kanai, Sekitoshi and Adachi, Kazuki and Chijiwa, Daiki},
  booktitle={IEEE/CVF Conference on Computer Vision and Pattern Recognition},
  pages={4256--4266},
  year={2025}
}

@inproceedings{lai2024veclip,
  title={Veclip: Improving clip training via visual-enriched captions},
  author={Lai, Zhengfeng and Zhang, Haotian and Zhang, Bowen and Wu, Wentao and Bai, Haoping and Timofeev, Aleksei and Du, Xianzhi and Gan, Zhe and Shan, Jiulong and Chuah, Chen-Nee and others},
  booktitle={European Conference on Computer Vision},
  pages={111--127},
  organization={Springer},
  year={2024}
}

@article{fahim2024s,
  title={It's not a modality gap: Characterizing and addressing the contrastive gap},
  author={Fahim, Abrar and Murphy, Alex and Fyshe, Alona},
  journal={arXiv preprint arXiv:2405.18570},
  year={2024}
}

@article{speakeranonym,
  title={Speaker Anonymization for Personal Information Protection Using Voice Conversion Techniques},
  author={Yoo, \{In Chul\} and Keonnyeong Lee and Seonggyun Leem and Hyunwoo Oh and Bonggu Ko and Dongsuk Yook},
  journal={IEEE Access},
  volume={8},
  pages={198637--198645},
  publisher={Institute of Electrical and Electronics Engineers Inc.},
  doi={10.1109/ACCESS.2020.3035416},
  issn={2169-3536},
  year={2020}
}

@inproceedings{MATeR,
  title={Modality-Aware Adaptation of Contrastive Language-Image Models},
  author={Long, Alexander and Ajanthan, Thalaiyasingam and Hengel, Anton},
  booktitle={International Conference on Learning Representations Workshop},
  year={2026}
}

@inproceedings{qian2019autovc,
  title={Autovc: Zero-shot voice style transfer with only autoencoder loss},
  author={Qian, Kaizhi and Zhang, Yang and Chang, Shiyu and Yang, Xuesong and Hasegawa-Johnson, Mark},
  booktitle={International Conference on Machine Learning},
  year={2019}
}

@inproceedings{lample2017fader,
  title={Fader networks: Manipulating images by sliding attributes},
  author={Lample, Guillaume and Zeghidour, Neil and Usunier, Nicolas and Bordes, Antoine and Denoyer, Ludovic and Ranzato, Marc'Aurelio},
  booktitle={Advances in Neural Information Processing Systems},
  year={2017}
}

@inproceedings{beta-VAE,
  title={beta-VAE: Learning Basic Visual Concepts with a Constrained Variational Framework},
  author={Higgins, Irina and Matthey, Loic and Pal, Arka and Burgess, Christopher and Glorot, Xavier and Botvinick, Matthew and Mohamed, Shakir and Lerchner, Alexander},
  booktitle={International Conference on Learning Representations},
  year={2017}
}

@inproceedings{kim2018disentangling,
  title={Disentangling by factorising},
  author={Kim, Hyunjik and Mnih, Andriy},
  booktitle={International Conference on Machine Learning},
  year={2018}
}

@inproceedings{chen2016infogan,
  title={Infogan: Interpretable representation learning by information maximizing generative adversarial nets},
  author={Chen, Xi and Duan, Yan and Houthooft, Rein and Schulman, John and Sutskever, Ilya and Abbeel, Pieter},
  booktitle={Advances in Neural Information Processing Systems},
  year={2016}
}

@article{Zhou_CoOP,
  title={Learning to prompt for vision-language models},
  author={Zhou, Kaiyang and Yang, Jingkang and Loy, Chen Change and Liu, Ziwei},
  journal={International Journal of Computer Vision},
  volume={130},
  number={9},
  pages={2337--2348},
  publisher={Springer},
  year={2022}
}

@inproceedings{Zhou_CoCoOP,
  title={Conditional prompt learning for vision-language models},
  author={Zhou, Kaiyang and Yang, Jingkang and Loy, Chen Change and Liu, Ziwei},
  booktitle={IEEE/CVF Conference on Computer Vision and Pattern Recognition},
  pages={16816--16825},
  year={2022}
}

@article{gao2024clip,
  title={Clip-adapter: Better vision-language models with feature adapters},
  author={Gao, Peng and Geng, Shijie and Zhang, Renrui and Ma, Teli and Fang, Rongyao and Zhang, Yongfeng and Li, Hongsheng and Qiao, Yu},
  journal={International Journal of Computer Vision},
  volume={132},
  number={2},
  pages={581--595},
  publisher={Springer},
  year={2024}
}

@inproceedings{zhang2021tip,
  title={Tip-adapter: Training-free clip-adapter for better vision-language modeling},
  author={Zhang, Renrui and Fang, Rongyao and Zhang, Wei and Gao, Peng and Li, Kunchang and Dai, Jifeng and Qiao, Yu and Li, Hongsheng},
  booktitle={European Conference on Computer Vision},
  year={2022}
}

@inproceedings{TPT,
  title={Test-time prompt tuning for zero-shot generalization in vision-language models},
  author={Shu, Manli and Nie, Weili and Huang, De-An and Yu, Zhiding and Goldstein, Tom and Anandkumar, Anima and Xiao, Chaowei},
  booktitle={Advances in Neural Information Processing Systems},
  year={2022}
}

@article{tschannen2025siglip,
  title={SigLIP 2: Multilingual Vision-Language Encoders with Improved Semantic Understanding, Localization, and Dense Features},
  author={Tschannen, Michael and Gritsenko, Alexey and Wang, Xiao and Naeem, Muhammad Ferjad and Alabdulmohsin, Ibrahim and Parthasarathy, Nikhil and Evans, Talfan and Beyer, Lucas and Xia, Ye and Mustafa, Basil and H\'enaff, Olivier and Harmsen, Jeremiah and Steiner, Andreas and Zhai, Xiaohua},
  journal={arXiv preprint arXiv:2502.14786},
  year={2025}
}

@inproceedings{coco,
  title={Microsoft coco: Common objects in context},
  author={Lin, Tsung-Yi and Maire, Michael and Belongie, Serge and Hays, James and Perona, Pietro and Ramanan, Deva and Doll{\'a}r, Piotr and Zitnick, C Lawrence},
  booktitle={European Conference on Computer Vision},
  pages={740--755},
  organization={Springer},
  year={2014}
}

@article{flickr,
  title={From image descriptions to visual denotations: New similarity metrics for semantic inference over event descriptions},
  author={Young, Peter and Lai, Alice and Hodosh, Micah and Hockenmaier, Julia},
  journal={Transactions of the Association for Computational Linguistics},
  volume={2},
  pages={67--78},
  year={2014}
}

@article{cifar,
  title={Learning multiple layers of features from tiny images},
  author={Krizhevsky, Alex and Hinton, Geoffrey and others},
  publisher={Toronto, ON, Canada},
  year={2009}
}

@misc{LeCun2010MNIST,
  title={The {MNIST} handwritten digit database},
  author={LeCun, Yann and Cortes, Corinna},
  year={2010}
}

@article{wah2011caltech,
  title={The caltech-ucsd birds-200-2011 dataset},
  author={Wah, Catherine and Branson, Steve and Welinder, Peter and Perona, Pietro and Belongie, Serge},
  publisher={California Institute of Technology},
  year={2011}
}

@inproceedings{KhoslaYaoJayadevaprakashFeiFei_FGVC2011,
  title={Novel Dataset for Fine-Grained Image Categorization},
  author={Aditya Khosla and Nityananda Jayadevaprakash and Bangpeng Yao and Li Fei-Fei},
  booktitle={First Workshop on Fine-Grained Visual Categorization, IEEE Conference on Computer Vision and Pattern Recognition},
  month={June},
  address={Colorado Springs, CO},
  year={2011}
}

@inproceedings{li2018intrinsic,
  title={Measuring the Intrinsic Dimension of Objective Landscapes},
  author={Li, Chunyuan and Farkhoor, Heerad and Liu, Rosanne and Yosinski, Jason},
  booktitle={International Conference on Learning Representations},
  year={2018}
}

@inproceedings{wisdom2016fullcapacity,
  title={Full-Capacity Unitary Recurrent Neural Networks},
  author={Wisdom, Scott and Powers, Thomas and Hershey, John R. and Le Roux, Jonathan and Atlas, Les},
  booktitle={Advances in Neural Information Processing Systems},
  year={2016}
}

@inproceedings{lezcano2019cheap,
  title={Cheap Orthogonal Constraints in Neural Networks: A Simple Parametrization of the Orthogonal and Unitary Group},
  author={Lezcano-Casado, Mario and Mart{\'i}nez-Rubio, David},
  booktitle={International Conference on Machine Learning},
  year={2019}
}

@inproceedings{wang2020understanding,
  title={Understanding contrastive representation learning through alignment and uniformity on the hypersphere},
  author={Wang, Tongzhou and Isola, Phillip},
  booktitle={International Conference on Machine Learning},
  year={2020}
}

@inproceedings{vedantam2015cider,
  title={Cider: Consensus-based image description evaluation},
  author={Vedantam, Ramakrishna and Lawrence Zitnick, C and Parikh, Devi},
  booktitle={IEEE/CVF Conference on Computer Vision and Pattern Recognition},
  pages={4566--4575},
  year={2015}
}

@inproceedings{anderson2016spice,
  title={Spice: Semantic propositional image caption evaluation},
  author={Anderson, Peter and Fernando, Basura and Johnson, Mark and Gould, Stephen},
  booktitle={European Conference on Computer Vision},
  year={2016}
}

@inproceedings{papineni2002bleu,
  title={Bleu: a method for automatic evaluation of machine translation},
  author={Papineni, Kishore and Roukos, Salim and Ward, Todd and Zhu, Wei-Jing},
  booktitle={Association for Computational Linguistics},
  year={2002}
}

@inproceedings{banerjee2005meteor,
  title={METEOR: An automatic metric for MT evaluation with improved correlation with human judgments},
  author={Banerjee, Satanjeev and Lavie, Alon},
  booktitle={Association for Computational Linguistics Workshop on Intrinsic and Extrinsic Evaluation Measures for Machine Translation and/or Summarization},
  year={2005}
}

@inproceedings{lin2004rouge,
  title={Rouge: A package for automatic evaluation of summaries},
  author={Lin, Chin-Yew},
  booktitle={Text Summarization Branches Out},
  pages={74--81},
  year={2004}
}

@inproceedings{arjovsky2017towards,
  title={Towards principled methods for training generative adversarial networks},
  author={Arjovsky, Martin and Bottou, L{\'e}on},
  booktitle={International Conference on Learning Representations},
  year={2017}
}

@inproceedings{ganin2015unsupervised,
  title={Unsupervised domain adaptation by backpropagation},
  author={Ganin, Yaroslav and Lempitsky, Victor},
  booktitle={International Conference on Machine Learning},
  year={2015}
}

@article{ganin2016domain,
  title={Domain-adversarial training of neural networks},
  author={Ganin, Yaroslav and Ustinova, Evgeniya and Ajakan, Hana and Germain, Pascal and Larochelle, Hugo and Laviolette, Fran{\c{c}}ois and March, Mario and Lempitsky, Victor},
  journal={Journal of Machine Learning Research},
  volume={17},
  number={59},
  pages={1--35},
  year={2016}
}

@book{boumal2023intromanifolds,
  title={An introduction to optimization on smooth manifolds},
  author={Boumal, Nicolas},
  publisher={Cambridge University Press},
  doi={10.1017/9781009166164},
  url={https://www.nicolasboumal.net/book},
  year={2023}
}

@book{hairer2006geometric,
  title={Geometric Numerical Integration: Structure-Preserving Algorithms for Ordinary Differential Equations},
  author={Hairer, Ernst and Lubich, Christian and Wanner, Gerhard},
  edition={2},
  publisher={Springer},
  doi={10.1007/3-540-30666-8},
  year={2006}
}

@article{timmermann2025semobridge,
  title={SeMoBridge: Semantic Modality Bridge for Efficient Few-Shot Adaptation of CLIP},
  author={Timmermann, Christoph and Lee, Hyunse and Lee, Woojin},
  journal={arXiv preprint arXiv:2509.26036},
  year={2025}
}

@article{yin2025distributional,
  title={Distributional vision-language alignment by cauchy-schwarz divergence},
  author={Yin, Wenzhe and Xiao, Zehao and Zhou, Pan and Yu, Shujian and Shen, Jiayi and Sonke, Jan-Jakob and Gavves, Efstratios},
  journal={arXiv preprint arXiv:2502.17028},
  year={2025}
}

@article{grassucci2026closing,
  title={Closing the Modality Gap Aligns Group-Wise Semantics},
  author={Grassucci, Eleonora and Cicchetti, Giordano and Frasca, Emanuele and Uncini, Aurelio and Comminiello, Danilo},
  journal={arXiv preprint arXiv:2601.18525},
  year={2026}
}

@inproceedings{NIPS2012_c399862d,
  title={ImageNet Classification with Deep Convolutional Neural Networks},
  author={Krizhevsky, Alex and Sutskever, Ilya and Hinton, Geoffrey E},
  editor={F. Pereira and C.J. Burges and L. Bottou and K. Weinberger},
  booktitle={Advances in Neural Information Processing Systems},
  pages={},
  publisher={Curran Associates, Inc.},
  url={https://proceedings.neurips.cc/paper_files/paper/2012/file/c399862d3b9d6b76c8436e924a68c45b-Paper.pdf},
  year={2012}
}

@inproceedings{chowers2026modality,
  title={Is the Modality Gap a Bug or a Feature? A Robustness Perspective},
  author={Chowers, Rhea and Naparstek, Oshri and Barzelay, Udi and Weiss, Yair},
  booktitle={IEEE/CVF Conference on Computer Vision and Pattern Recognition},
  pages={30288--30298},
  year={2026}
}

@inproceedings{tang2026binding,
  title={Binding Multiple Modalities via Multimodal Wasserstein Barycenter},
  author={Tang, Xiaole and Xu, Jiayi and Gu, Xiang and Yang, Yan and Sun, Jian},
  booktitle={Advances in Neural Information Processing Systems},
  year={2026}
}

@inproceedings{papadimitriou2025interpreting,
  title={Interpreting the Linear Structure of Vision-Language Model Embedding Spaces},
  author={Papadimitriou, Isabel and Su, Huangyuan and Fel, Thomas and Kakade, Sham and Gil, Stephanie},
  booktitle={Conference on Language Modeling},
  year={2025}
}

@inproceedings{bangachev2025global,
  title={Global Minimizers of Sigmoid Contrastive Loss},
  author={Bangachev, Kiril and Bresler, Guy and Noman, Iliyas and Polyanskiy, Yury},
  booktitle={Advances in Neural Information Processing Systems},
  year={2025}
}

@inproceedings{herzog2026reevaluating,
  title={Reevaluating the Intra-Modal Misalignment Hypothesis in {CLIP}},
  author={Herzog, Jonas and Wang, Yue},
  booktitle={IEEE/CVF Conference on Computer Vision and Pattern Recognition},
  pages={24310--24319},
  year={2026}
}

\clearpage
\setcounter{page}{1}
\title{Supplementary Materials}
\maketitle

\renewcommand{\thefigure}{S\arabic{figure}}
\renewcommand{\thetable}{S\arabic{table}}
\renewcommand{\theequation}{S\arabic{equation}}
\renewcommand{\thealgorithm}{S\arabic{algorithm}}

\setcounter{section}{0}
\setcounter{figure}{0}
\setcounter{table}{0}
\setcounter{equation}{0}
\setcounter{algorithm}{0}
\section{Additional Explanation for Method}
\noindent\textbf{Multi-step Tangent-space Composition.} 
At each step $k$, the update by $\Delta v_k$ is performed in the tangent space at the newly updated point; thus, the tangent-space projection and the mapping back onto the hypersphere are repeated at every step.

\begin{algorithm}[t]
\caption{Multi-step Tangent space Composition (MTC)}
\label{alg:multistep_reproj}
\begin{algorithmic}[1]
\Require Semantic embedding $s \in \mathbb{S}^{d-1}\subset \mathbb{R}^d$, modality bias vector $m \in \mathbb{R}^d$, steps $K \in \mathbb{N}$
\Ensure Composed embedding $z' \in \mathbb{S}^{d-1}$
\State $x_0 \gets s$, \quad $\Delta \gets 1/K$

\For{$k = 0, 1, \dots, K-1$}
    \State $v_k \gets \mathrm{Proj}_{T_{x_k}}(m)$ \Comment{Equation~\ref{eq:mtc-direction}} 
    \State $x_{k+1} \gets \mathrm{Exp}_{x_k}(\Delta\,v_k)$ \Comment{Equation~\ref{eq:mtc-update}}
\EndFor
\State $z' \gets x_K$
\end{algorithmic}
\end{algorithm}

\section{Additional Experiments Setup}

\noindent\textbf{Additional Implementation Details.} 
All experiments follow the standard train/test split of each target dataset: SMDC heads and trainable post-encoder baselines are trained only on the training split, while all reported results are computed on the held-out test split.
For fixed post-hoc baselines, dataset-level statistics such as modality means or centroids are also estimated only from the training split and then applied unchanged to the test split.
Experiments are conducted on a single NVIDIA RTX 6000 GPU. 
For experiments reported without standard deviations, results are from a single run with a fixed random seed of 42.
We train SMDC heads for 20 epochs using a batch size of 2048 and a learning rate of $5\times10^{-4}$, while keeping the frozen embeddings extracted from the original CLIP~\cite{CLIP} and SigLIP2~\cite{tschannen2025siglip} encoders. 
This experimental design is intentional. 
Our goal is not to fine-tune or adapt the pretrained vision-language encoders themselves, but to refine their output representations by disentangling modality-specific factors with only lightweight additional modules. In other words, the proposed method operates as a post-encoder embedding refinement framework, rather than an encoder tuning approach. We emphasize this point again here because the distinction is important for interpreting both the scope and the computational cost of our method.

A detail not covered in the main paper is the comparison with $MG$. 
As noted in Fig.~\ref{fig:problem_mean}, $MG_{Shift}$, which shifts image embeddings toward text embeddings using a global mean offset, suffers from distortion due to its reliance on a single global correction. 
To alleviate this issue, $MG_{Mid}$ shifts both modality embeddings toward an intermediate point. 
As shown in the retrieval results in Tab.~\ref{tab:main_table_full}, $MG_{Mid}$ performs better than $MG_{Shift}$, but still remains below the original CLIP, suggesting that partial mitigation of distortion is insufficient to preserve the relational structure of the embedding space.

We additionally report $q$-NN experiments in the main text. 
Here, $q$-NN is identical to conventional $k$-NN, with $q$ used solely to avoid confusion with $K$, the number of MTC steps.

\noindent{\textbf{Classification.}} The experiments used to examine whether modality information remains in the semantic embeddings and the image classification results are both conducted under a linear probing protocol. Specifically, a single linear layer is used as the classifier on top of the extracted embeddings. This setup allows us to assess the quality of the learned representations while minimizing the influence of additional modeling capacity. For the image classification experiments, text inputs are constructed in the form of ``a photo of \{class label\},'' as described in the main paper, and the corresponding text embeddings are extracted from the frozen CLIP and SigLIP2 encoders. This ensures that the evaluation remains consistent with the frozen-encoder setting adopted throughout the paper.

\noindent{\textbf{Image Captioning.}} 
Following the image-captioning evaluation protocol of prior work~\cite{ModalityGap}, we conduct both training and testing exclusively on the COCO dataset. 
Unlike the prior setting, which was designed to evaluate performance in an image-only scenario, our experiment investigates whether modality-gap-corrected image embeddings benefit image captioning as a downstream task. 
Specifically, we train an image-captioning model~\cite{mokady2021clipcap} using the corrected image embeddings and evaluate their effectiveness for caption generation.

\section{Additional Experiments}
\subsection{Comparison with Prior Methods}
\begin{figure}[t]
\centering
\includegraphics[width=1\linewidth]{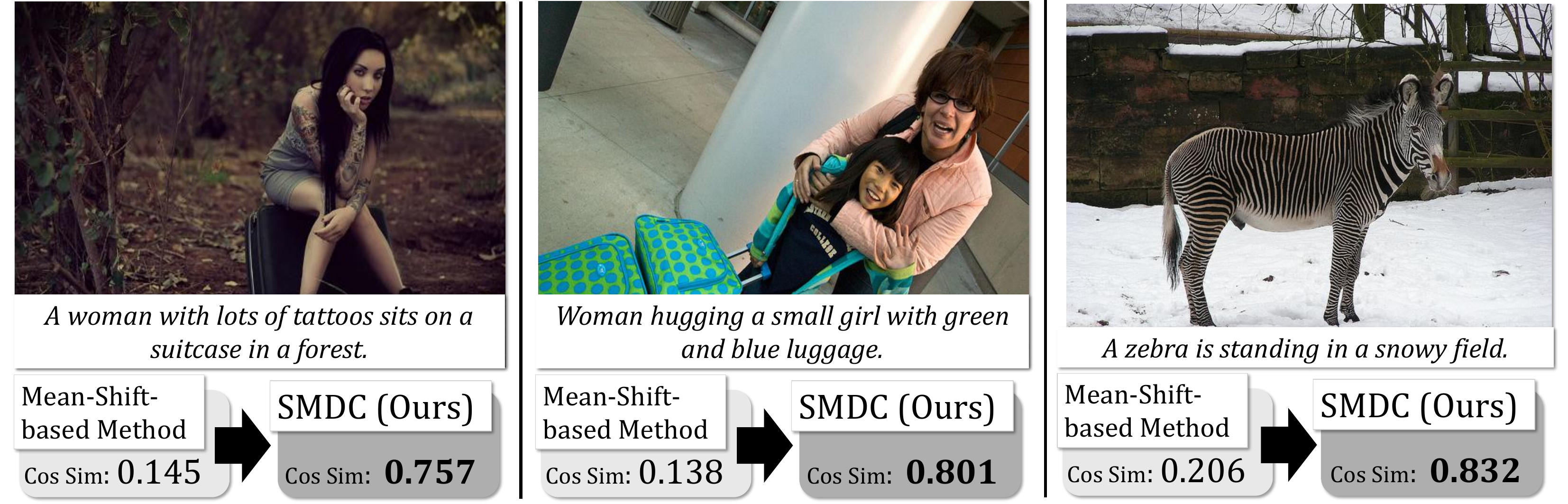}
\caption{\textbf{Failure Cases of Global Correction.}
Images are sampled from COCO and visualize high-deviation cases where Global (mean-shift) correction distorts matched vision-language embeddings, resulting in low cosine similarity. In contrast, SMDC preserves their alignment.}
\label{fig:problem_fig}
\vspace{-10pt}
\end{figure}

\noindent\textbf{Failure Cases of Global Correction.}
Fig.~\ref{fig:problem_fig} shows representative examples of the distortion observed in high-deviation samples, as discussed in Fig.~\ref{fig:problem_mean}.
Although each image-text pair is semantically well aligned, hypersphere-agnostic Global (mean-shift) correction substantially lowers their cosine similarity by distorting the embedding geometry.
In contrast, SMDC preserves the alignment between matched vision-language embeddings by performing instance-wise modality decomposition on the hypersphere.

\noindent{\textbf{Adapter-based Methods.}} 
In the main paper, we primarily compare SMDC with modality-gap-closing methods.
However, SMDC can also be interpreted as a lightweight refinement of frozen CLIP embeddings using a small post-encoder adapter.
From this perspective, we additionally compare SMDC with adapter-compatible objectives, including CLIP-Refine~\cite{yamaguchi2025post} and CS-Aligner~\cite{yin2025distributional}.
For a fair comparison, all adapter-based variants are implemented using the same 3-layer MLP architecture as our semantic decomposer.

\noindent\textbf{Additional Retrieval Experiment.}
As shown in~\ref{tab:main_table_full}, the same evaluation on SigLIP2 further reveals clear differences across joint embedding spaces. 
On SigLIP2, hypersphere-aware rotation~\cite{freenor2025steering} and the learnable baseline $I0T_{\text{Async}}$~\cite{I0T} remain effective, whereas mean-shift-based methods provide only limited gains, suggesting that SigLIP2 does not fully satisfy the assumptions underlying centroid-shift corrections. 
We further include comparisons with adapter-based methods, namely CLIP-Refine and CS-Aligner.

\begin{table*}[t]
\centering
\resizebox{\textwidth}{!}{
\begin{tabular}{l | rrrrrrr | rrrrrrr}
\toprule

& \multicolumn{7}{c|}{\textbf{COCO}}
& \multicolumn{7}{c}{\textbf{Flickr30k}} \\

\cmidrule{2-15}

 \multirow{2}{*}{\textbf{Method}}
&\multicolumn{1}{c}{\multirow{2}{*}{Cos}} & \multicolumn{1}{c}{\multirow{2}{*}{L2M$\downarrow$}} & \multicolumn{1}{c}{\multirow{2}{*}{RMG$\downarrow$}} & \multicolumn{1}{c}{I2T} & \multicolumn{1}{c}{I2T} & \multicolumn{1}{c}{T2I} & \multicolumn{1}{c|}{T2I} & \multicolumn{1}{c}{\multirow{2}{*}{Cos}} & \multicolumn{1}{c}{\multirow{2}{*}{L2M$\downarrow$}} & \multicolumn{1}{c}{\multirow{2}{*}{RMG$\downarrow$}} & \multicolumn{1}{c}{I2T} & \multicolumn{1}{c}{I2T} & \multicolumn{1}{c}{T2I} & \multicolumn{1}{c}{T2I} \\
 & & & & \multicolumn{1}{c}{R@1} & \multicolumn{1}{c}{R@5} & \multicolumn{1}{c}{R@1} & \multicolumn{1}{c|}{R@5} &  & & & \multicolumn{1}{c}{R@1} & \multicolumn{1}{c}{R@5} & \multicolumn{1}{c}{R@1} & \multicolumn{1}{c}{R@5}  \\
\midrule
\textbf{CLIP}     &  0.255  &  0.821  &  0.563  &38.20&62.40&34.68&59.34&  0.278  & 0.767  &  0.543  &  77.02  &  94.18  &  74.95  &  93.10 \\

\arrayrulecolor{gray!60}
                                  
\midrule

- $MG_{Shift}$           &  0.565  &  0.060  &  0.412  &  15.18  &  33.50  &  22.16  &  40.94  &  0.515  &  0.211  &  0.422  &  33.23  &  56.31  &  54.14  &  78.90 \\

\midrule
- $MG_{Mid}$        &  0.514  &  0.057  &  0.413  &  20.10  &  42.72  &  25.30  &  46.12  &  0.493  &  0.202  &  0.421  &  45.36  &  71.70  &  61.83  &  85.21 \\

\midrule
- $C^3$              &  0.300  &   \underline{0.030} & 0.411 & 35.02 & 59.64 & 33.50 & 58.64  &  0.299 & 0.181 & 0.416 & 71.50 & 92.41 & 75.84 & 93.89 \\
\midrule
- $I0T_{Post}$      &  0.300  &  \underline{0.030}  &  0.411  &  35.06  &  59.62  &  33.46  &  58.56  &  0.299  &  0.181  &  0.416  &  71.40  &  92.41  &  75.84  &  93.89 \\
\midrule
- $I0T_{Async}$      &  0.297  &  \textbf{0.014}  &  0.412  &  35.68  &  59.30  &  32.80  &  56.80  &  0.294  &  \textbf{0.011}  &  0.413  &  72.58  &  92.31  &  74.75  &  92.11 \\
\midrule
- $MR$     &  0.594  &  0.357  &  0.462  &   4.40  &  13.08  &   9.18  &  20.34  &  0.531  &  0.436  &  0.476  &  12.03  &  26.04  &  17.16  &  33.23 \\
\midrule
- CLIP-Refine &0.523&0.308&0.330&\textbf{44.44}&\underline{72.32}&\underline{43.92}&\underline{71.56}&0.554&0.202&0.311&\textbf{81.85}&\underline{95.75}&\textbf{82.34}&\underline{95.85}\\
\midrule
- CS-Aligner&\underline{0.644}&0.172&\textbf{0.263}&41.62&70.86&42.06&70.54&\textbf{0.638}&0.078&\textbf{0.266}&79.48&95.56&80.37&95.56\\

\midrule
\rowcolor{cyan!10}
&  \textbf{0.647}
&  0.095  
&  \underline{0.262}  
&  \underline{43.54}  
&  \textbf{72.93}  
&  \textbf{44.13}  
&  \textbf{72.68}  
&  \underline{0.633}  
&  \underline{0.077}  
&  \underline{0.269}  
&  \underline{81.02}  
&  \textbf{95.92}  
&  \underline{81.28}  
&  \textbf{96.53} \\
\rowcolor{cyan!10}
 \multirow{-2}{*}{- SMDC (Ours) }          
&  \small $\pm$ 0.002
&  \small $\pm$ 0.003  
&  \small $\pm$ 0.002
&  \small $\pm$ 0.19
&  \small $\pm$ 0.21
&  \small $\pm$ 0.14  
&  \small $\pm$ 0.17
&  \small $\pm$ 0.001  
&  \small $\pm$ 0.004
&  \small $\pm$ 0.000  
&  \small $\pm$ 0.50 
&  \small $\pm$ 0.25  
&  \small $\pm$ 0.24  
&  \small $\pm$ 0.26 \\

\arrayrulecolor{black}
\midrule

\textbf{SigLIP2} &  0.151  & 1.058  &  0.647  &  45.50  & 71.90  &  46.50  & 72.18  &  0.165  &  1.007  &  0.624  & \textbf{81.76}  &  \textbf{95.46}  &  81.76  &  95.17 \\
\arrayrulecolor{gray!60}

\midrule
- $MG_{Shift}$    &  \textbf{0.652}  &  0.508  &  0.602  &   0.16  &   0.62  &   0.14  &   0.44  &  \textbf{0.667}  &  0.558  &  0.606  &  00.69  &   1.18  &   0.99  &   2.86 \\

\midrule
- $MG_{Mid}$    & 0.579  &  1.986  &  0.995  &  45.06  &  71.06  &  44.82  &  70.10  & 0.576  &  1.984  &  0.994  &  78.90  &  94.38  &  81.07  &  94.77 \\

\midrule
- $C^3$          &  0.029  &  1.341  &  0.887  &   0.02  &   0.20  &   0.02  &   0.10  &  0.008  &  1.312  &  0.882  &   0.10  &   0.49  &   0.00  &   0.59 \\

\midrule
- $I0T_{Post}$     &  0.033  &  1.435  &  0.994  &   0.30  &   1.74  &   0.04  &   0.36  &  0.010  &  1.404  &  0.994  &   1.48  &   3.65  &   0.99  &   3.65 \\

\midrule
- $I0T_{Async}$     &  0.354  &  \textbf{0.021}  &  0.392  &  40.68  &  66.34  &  42.50  &  67.22  &  0.335  &  \textbf{0.021}  &  0.399  &  76.13  &  93.00  &  78.80  &  93.10 \\

\midrule
- $MR$    &  0.730  &  0.353  &  0.465  &   4.68  &  13.22  &  16.70  &  34.06  &  \underline{0.644}  &  0.440  &  0.493  &  11.05  &  19.33  &  32.64  &  55.23 \\

\midrule

- CLIP-Refine &0.537&0.325&0.327&\textbf{48.30}&\underline{75.98}&\textbf{48.04}&\underline{74.92}&0.566&0.228&0.307&80.77&\textbf{95.46}&\underline{82.05}&\underline{95.26}\\

\midrule
- CS-Aligner &\underline{0.639}&0.190 & \textbf{0.266} &47.58&74.94&47.22&73.72&0.639&0.084& \underline{0.265} &80.27&95.06&81.26&\underline{95.26}\\
\midrule
\rowcolor{cyan!10}
&  \underline{0.639}  
&  \underline{0.132}  
&  \underline{0.267}  
&  \underline{48.07}  
&  \textbf{76.02}  
&  \underline{47.95}  
&  \textbf{75.38}  
&  0.633
&  \underline{0.070}  
&  \textbf{0.267}  
&  \underline{81.02}  
&  \underline{95.42}  
&  \textbf{82.45}  
&  \textbf{95.48} \\
\rowcolor{cyan!10}
\multirow{-2}{*}{- SMDC (Ours) }
&  \small $\pm$ 0.002 
&  \small $\pm$ 0.004
&  \small $\pm$ 0.002
&  \small $\pm$ 0.15
&  \small $\pm$ 0.16
&  \small $\pm$ 0.16
&  \small $\pm$ 0.14
&  \small $\pm$ 0.000
&  \small $\pm$ 0.004
&  \small $\pm$ 0.004
&  \small $\pm$ 0.31
&  \small $\pm$ 0.19
&  \small $\pm$ 0.39
&  \small $\pm$ 0.25 \\

\arrayrulecolor{black}

\bottomrule
\end{tabular}
}
\caption{\textbf{Comparison on COCO and Flickr30k Cross-modal Retrieval Datasets.}
The best performance is highlighted in \textbf{bold}, and the second-best is \underline{underlined}. Even with the inclusion of adapter-based methods as additional baselines, SMDC remains broadly competitive with the baselines.
}
\label{tab:main_table_full}

\end{table*}

\noindent\textbf{Additional Classification Experiment.}
As shown in Tab.~\ref{tab:main_table_cls_full}, we additionally report results on SigLIP2, which were not included in the main text, together with comparisons against adapter-based methods. 
Across all settings, SMDC consistently outperforms the competing approaches.


\begin{table}[tb]
\centering

\setlength{\tabcolsep}{3pt}        
\renewcommand{\arraystretch}{0.95} 
\small

\resizebox{1\linewidth}{!}{     
\begin{tabular}{l | r r r r r r}
\toprule
\multicolumn{1}{c}{\textbf{Method}} & \multicolumn{1}{c}{\textbf{Cifar10}} & \multicolumn{1}{c}{\textbf{Cifar100}} & \multicolumn{1}{c}{\textbf{MNIST}} & \multicolumn{1}{c}{\textbf{CUB}} & \multicolumn{1}{c}{\textbf{SDogs}} & \multicolumn{1}{c}{\textbf{ImageNet}}\\
\midrule
CLIP                   & 96.92 & 81.17 & 89.17 &  69.90 & 75.64 & 83.35 \\
\arrayrulecolor{gray!60}
\midrule
- $MG_{Shift}$  & 96.86 & 81.10 & 89.16 &  70.69 & 75.91 & 83.26\\
\midrule
- $MG_{Mid}$    & 96.94 & 81.28 & 90.34 &  71.57 & 76.05 & 83.35\\
\midrule
- $I0T_{Post}$          & 97.01 & 81.90 & 95.30 &  74.68 & \underline{78.25} & 83.38\\
\midrule
- $I0T_{Async}$         & 96.95 & 81.79 & 95.04 &  74.01 & 77.26 & 83.36\\
\midrule
- $RISE$ & 96.68 & 79.97 & 80.65 & 66.26 & 74.15 & 82.43 \\
\midrule

- CLIP-Refine &96.83&81.10&87.40&\underline{79.39}&76.11&\textbf{84.33}\\
\midrule
- CS-Aligner&\underline{97.10}&\underline{82.03}&\underline{95.98}&78.62&74.24&\underline{84.19}\\
\midrule
\rowcolor{cyan!10}
& \textbf{98.31} 
& \textbf{87.43} 
& \textbf{99.02} 
& \textbf{80.77} 
& \textbf{83.06} 
& 83.49\\
\rowcolor{cyan!10}
\multirow{-2}{*}{- SMDC (Ours) } 
&  \small $\pm$ 0.25
&  \small $\pm$ 0.62
&  \small $\pm$ 0.07
&  \small $\pm$ 0.42
&  \small $\pm$ 0.40
&  \small $\pm$ 0.15\\
\arrayrulecolor{black}
\midrule
SigLip2 & 94.66 & 77.54 & 93.80 &  59.23 & 77.52 &83.38
\\
\arrayrulecolor{gray!60}
\midrule
- $MG_{Shift}$     & 90.88 & 32.91 & 11.69 &  2.92 & 17.66 &77.55
\\
\midrule
- $MG_{Mid}$       & 93.94 & 63.89 & 35.46 &  9.13 & 50.77 &81.52
\\
\midrule
- $I0T_{Post}$    & 94.25 & 63.94 & 34.54 & 14.17 & 36.20 &82.45
\\
\midrule
- $I0T_{Async}$    & 93.73 & 73.36 & 92.18 &  9.25 & 29.41 &83.28\\
\midrule
- $RISE$ & 94.54 & 75.66 & 79.40 &  18.55 & 73.15 &83.77\\
\midrule

- CLIP-Refine&94.01&\underline{79.67}&90.73&\textbf{76.44}&\underline{78.72}&\underline{84.11}\\
\midrule
- CS-Aligner&\underline{95.30}&79.63&\underline{96.72}&\underline{74.53}&76.86&\underline{84.11}\\
\midrule
\rowcolor{cyan!10}
& \textbf{96.92} 
& \textbf{84.08} 
& \textbf{99.10} 
& 68.01
& \textbf{81.53}  
& \textbf{84.20}\\
\rowcolor{cyan!10}
\multirow{-2}{*}{- SMDC (Ours) }
&  \small $\pm$ 0.09
&  \small $\pm$ 0.67
&  \small $\pm$ 0.05
&  \small $\pm$ 0.38
&  \small $\pm$ 0.26
&  \small $\pm$ 0.13\\
\arrayrulecolor{black}
\bottomrule
\end{tabular}
} 
\caption{\textbf{Comparison on Classification Datasets.} Even with the inclusion of adapter-based methods as additional baselines, SMDC generally outperforms them.}
\label{tab:main_table_cls_full}

\end{table}

\noindent\textbf{Additional Image Captioning Experiment.}
Beyond deterministic tasks such as retrieval and classification, we also compare our method with adapter-based approaches on the generative task of image captioning. 
As shown in~\ref{tab:main_table_cap_adapter}, the proposed SMDC achieves strong performance across all evaluation metrics.
\begin{table}[tb]
\centering

\setlength{\tabcolsep}{3pt}      
\renewcommand{\arraystretch}{0.95} 
\small

\resizebox{1\linewidth}{!}{ 
\begin{tabular}{l | c | c c c c c}
\toprule
\multicolumn{1}{c|}{\textbf{Method}} & \multicolumn{1}{c|}{\textbf{Back.}} & \textbf{B@4} & \textbf{M} & \textbf{R} & \textbf{C} & \textbf{S} \\
\midrule
CLIPCap & CLIP & 31.9 & 27.1 & 55.1 & 110.0 & 20.2\\
\arrayrulecolor{gray!60}
\midrule
CLIP-Refine & CLIP  &33.0 & 28.4 & \underline{56.1} & \underline{113.7} & \underline{21.2} \\
\midrule
CS-Aligner & CLIP & \underline{33.3} & \underline{28.5} & \underline{56.1} & \underline{113.7} & \underline{21.2} \\
\midrule
\rowcolor{cyan!10}
 &
 & \textbf{33.6} 
 & \textbf{28.6} 
 & \textbf{56.4} 
 & \textbf{114.6} 
 & \textbf{21.3} \\
\rowcolor{cyan!10}
\multirow{-2}{*}{SMDC (Ours) }  
& \multirow{-2}{*}{CLIP} 
& \small $\pm$ 0.1
& \small $\pm$ 0.0
& \small $\pm$ 0.1
& \small $\pm$ 0.3
& \small $\pm$ 0.1\\
\arrayrulecolor{black}

\bottomrule
\end{tabular}
} 
\caption{\textbf{Comparison on the COCO Image Captioning Dataset against Adapter-based Methods.} The proposed SMDC achieves the best performance among the adapter-based methods.}
\label{tab:main_table_cap_adapter}

\end{table}

\noindent\textbf{Cross-Dataset Transfer of SMDC Heads.}
SMDC is primarily designed to reduce the modality gap through instance-wise decomposition, and our main experiments follow the standard same-dataset train/test protocol used in prior modality-gap correction studies.
Nevertheless, we additionally examine whether the learned SMDC heads transfer across datasets.
Specifically, we train the SMDC heads on COCO or Flickr30K, freeze them, and then evaluate the resulting semantic embeddings on downstream image classification datasets using the same linear-probing protocol.
As shown in Tab.~\ref{cross_dataset}, the heads trained on COCO or Flickr30K still improve over the original CLIP features on most classification datasets, suggesting that the learned decomposition is not restricted to the dataset on which the heads were trained.
We include this experiment in the supplementary material as an additional transfer analysis rather than as the main evaluation setting, since cross-dataset transfer has not been the primary benchmark in prior modality-gap correction work.
\begin{table}
  \centering
  \resizebox{1\columnwidth}{!}{
  \begin{tabular}{l|c|cccccc}
    \toprule
    Method     & Cross-Dataset     & Cifar10 & Cifar100 & MNIST & CUB & SDog & ImageNet\\
    \midrule
    CLIP & -  & 96.92 & 81.17 & 89.17 & 69.9  & 75.64 & \underline{83.35}\\
    $MG_{\text{Shift}}$  & -  & 96.86 & 81.10 & 89.16 & 70.69 & \underline{75.91}&  83.26\\
    \midrule
    SMDC & COCO  & 97.59 & \underline{84.43} & 97.95 & 80.00 & 71.43 & 81.05\\
    SMDC & Flickr30K & \underline{97.84} & 84.38 & \underline{98.14} & \textbf{80.88} & 71.93 & 82.32\\
    SMDC & -  & \textbf{98.01} & \textbf{86.35} & \textbf{98.97} & \underline{80.34} & \textbf{83.19} & \textbf{83.44}\\
    \bottomrule
  \end{tabular}
  }
      \caption{\textbf{Cross-Dataset Generalization Results.} Under the cross-dataset setting, our method outperforms prior approaches on classification benchmarks and remains competitive, although it performs below the same-dataset setting where the head is trained and evaluated on the target dataset.}
  \label{cross_dataset}

\end{table}

\noindent\textbf{Modality Vector Analysis.}
Prior works~\cite{ModalityGap,zhang2024connect,I0T} suggest that modality-specific bias in CLIP-like embedding spaces is largely captured by the mean direction of each modality.
While SMDC predicts an instance-wise modality vector for each sample rather than applying a single global correction, the average direction of these vectors should still be consistent with the global modality direction if they capture modality-specific bias.

On the COCO test set, the mean of the decomposed modality vectors is almost perfectly aligned with the global modality direction computed from the frozen CLIP embeddings, with cosine similarities of 0.999 for vision and 1.000 for language.
At the same time, the predicted modality vectors exhibit non-negligible sample-wise variations, with standard deviations of 0.080 for vision and 0.082 for language.
This indicates that SMDC captures the dominant global modality direction while also modeling instance-dependent deviations around it.
Together with the comparison to prior mean-based baselines, these results support that modeling modality bias at the instance level is more effective than applying a single global correction for reducing the modality gap and improving downstream performance.

\subsection{Design Choices}
\noindent\textbf{Embedding Decomposer Architecture.}
We evaluate several architectures for the SMDC decomposer such as semantic decomposer $D^s$ and modality decomposer $D^m$, including a linear layer (Lin), an orthogonal layer (Orth), a residual design (Res), and multi-layer perceptrons (MLP), as illustrated in Tab.~\ref{tab:decomposer_architecture_choices}.
For the modality decomposer, we compare a Lin against an MLP.
Motivated by hyperspherical formulations~\cite{freenor2025steering}, we include an orthogonal layer as a rotation-preserving baseline for the semantic decomposer.
However, this choice is not competitive in our setting.
We attribute this to the fact that overly restrictive parameter constraints shrink the effective hypothesis space, which can hinder optimization and degrade representation quality, consistent with prior observations on constrained parameterizations~\cite{li2018intrinsic, wisdom2016fullcapacity, lezcano2019cheap}.

To preserve the original CLIP embedding information, we also consider a Res that adds the output of the semantic decomposer to the input CLIP embedding.
This modification yields no substantial performance difference, suggesting that the baseline semantic mapping already retains sufficient information for our objectives.

Empirically, a 3-layer MLP achieves retrieval performance comparable to deeper variants (5- and 7-layer MLP).
For the modality branch, we assess reconstruction quality via $z'$, and a single linear layer performs best.
Overall, these results indicate that SMDC is effective, with a lightweight design comprising a shallow MLP for the semantic branch and a single Lin for the modality branch.

\begin{table}[tb]
\centering

  \footnotesize
  \setlength{\tabcolsep}{3pt}
  \renewcommand{\arraystretch}{0.95}
    \begin{tabular}{ll | rr | rr}
      \toprule
      \multirow{3}{*}{\textbf{$D^s$}} & \multirow{3}{*}{\textbf{$D^m$}} & \multicolumn{2}{c|}{\textbf{COCO}} & \multicolumn{2}{c}{\textbf{Flickr30k}} \\
      \cmidrule(lr){3-4} \cmidrule(lr){5-6}
      & & $s \rightarrow s$ & $z' \rightarrow z$ & $s \rightarrow s$ & $z' \rightarrow z$ \\
      & & \multicolumn{1}{c}{Sum R} & \multicolumn{1}{c|}{Sum R} & \multicolumn{1}{c}{Sum R} & \multicolumn{1}{c}{Sum R} \\
      \midrule
      \multicolumn{2}{c|}{CLIP} &194.62& \multicolumn{1}{c|}{-} & 339.25 & \multicolumn{1}{c}{-} \\
      \midrule
      Lin  & Lin & 228.36 & 183.70 & 354.93 & 294.58 \\
      Lin  & MLP & 228.32 & 163.42 & 354.34 &   1.18 \\
      Orth & Lin & 188.58 & 191.40 & 330.87 & 300.79 \\
      Orth & MLP & 187.68 & 6.16   & 331.26 &   1.38 \\
      \rowcolor{cyan!10}
      MLP  & Lin & \underline{232.88} & \textbf{194.88} & \underline{354.83} & \underline{336.09} \\
      MLP  & MLP & 232.62 & 122.20 & 350.89 &   1.38 \\
      MLP  & 5-MLP & 227.10 & 73.94  & 339.34 & 1.18\\
      MLP  & 7-MLP & 220.82 & 0.66  & 349.21 & 1.18\\
      \arrayrulecolor{gray!60}
      \midrule
      5-MLP  & Lin & \textbf{232.89} & \underline{194.89} & 354.80 & \textbf{336.11} \\
      7-MLP  & Lin & 232.86 & 194.90 & \textbf{354.86} & 336.05 \\
      Res-Lin  & Lin & 227.58 & 179.84 & 353.68 & 293.46\\
      Res-MLP  & Lin & 230.02 & 193.79 & 354.57 & 335.98\\
      \arrayrulecolor{black}
      \bottomrule
    \end{tabular}
  \caption{\textbf{Decomposer Architecture Choices.} Unless stated otherwise, MLP denotes a 3-layer MLP. An MLP $D^s$ with a linear $D^m$ was sufficient under our performance--complexity trade-off. We observe that reconstruction fails when $D^m$ is implemented with a non-linear module instead of a linear layer.}
  \label{tab:decomposer_architecture_choices}

\end{table}

\noindent\textbf{Classifier Ablations.}
We ablate the depth of the modality classifier and find that a 5-layer MLP provides the best trade-off: shallower classifiers are insufficient to suppress modality leakage, while deeper ones yield diminishing or negative returns, likely due to an overly strong adversary that destabilizes the feature optimization, as shown in Tab.~\ref{tab:classifier_ablation}.
This observation is consistent with adversarial representation learning, where balancing the discriminator strength is important for stable and informative gradients~\cite{arjovsky2017towards, ganin2015unsupervised, ganin2016domain}.

In Tab.~\ref{tab:classifier_sharing}, sharing a single modality classifier between $s$ and $m$ yields slightly better performance than using separate classifiers.

\noindent\textbf{Weight Sharing in Decomposer.}
In the current design, the decomposer that factorizes an embedding into a semantic embedding and a modality vector is fully separated across modalities, consisting of a vision semantic decomposer, a vision modality decomposer, a language semantic decomposer, and a language modality decomposer. From the perspective of parameter efficiency, one may consider a more compact design in which some of these modules share weights across modalities.

Motivated by this possibility, we conduct an ablation study on weight sharing between the vision and language branches. In particular, under our assumption that the semantic decomposer and the modality decomposer should play distinct roles and therefore maintain separate parameterizations, we examine several variants in which the vision and language modalities share the semantic decomposer, the modality decomposer, or both. As shown in Tab.~\ref{tab:decomposer_weight_sharing_ablation}, the fully unshared design consistently yields the best performance among all configurations.


\begin{table}[tb]
  \centering
  \footnotesize
  \setlength{\tabcolsep}{3pt}
  \renewcommand{\arraystretch}{0.95}

    \begin{tabular}{c | cc | cc}
      \toprule
      & \multicolumn{2}{c|}{\textbf{COCO}} & \multicolumn{2}{c}{\textbf{Flickr30k}} \\
      \cmidrule(lr){2-3} \cmidrule(lr){4-5}
      \textbf{Layer} & $s \rightarrow s$ & $z' \rightarrow z$ & $s \rightarrow s$ & $z' \rightarrow z$ \\
      \textbf{num} & Sum R & Sum R & Sum R & Sum R \\
      \midrule
      CLIP & 194.62 & - & 339.25 & - \\
      \midrule
      1 & 231.82 & 139.60 & 353.77 & 280.80 \\
      3 & \underline{232.85} & \underline{186.04} & \underline{354.80} & \underline{327.24} \\
      \rowcolor{cyan!10}
      5 & \textbf{232.88} & \textbf{194.88} & \textbf{354.83} & \textbf{336.09} \\
      7 & 232.14 & 177.82 & 354.09 & 319.03 \\
      \bottomrule
    \end{tabular}
      \caption{\textbf{Classifier Layer Ablation Study.} We denote the sum of I2T R@1/R@5 and T2I R@1/R@5 as SumR. $s \rightarrow s$ denotes retrieval performed between the decomposed semantic embeddings $s$.
$z' \rightarrow z$ denotes retrieval of the original embeddings $z$ using the composed embeddings $z'$, where $z'$ is obtained by composing $s$ and $m$. The closer the Sum R of $z' \rightarrow z$ is to the original CLIP baseline $z \rightarrow z$ Sum R, the better. A 5-layer MLP yields the best performance--complexity trade-off for the SMDC classifier.} 
  \label{tab:classifier_ablation}

\end{table}

\begin{table}[tb]
\centering
  \resizebox{0.85\linewidth}{!}{%
    \begin{tabular}{l | cc | cc}
      \toprule
      \multicolumn{1}{c|}{\multirow{3}{*}{\textbf{Method}}} & \multicolumn{2}{c|}{\textbf{COCO}} & \multicolumn{2}{c}{\textbf{Flickr30k}} \\
      \cmidrule(lr){2-3} \cmidrule(lr){4-5}
      \multicolumn{1}{c|}{} & $s \rightarrow s$ & $z' \rightarrow z$ & $s \rightarrow s$ & $z' \rightarrow z$ \\
      \multicolumn{1}{c|}{} & Sum R & Sum R & Sum R & Sum R \\
      \midrule
      CLIP & 194.62 & - & 339.25 & - \\
      \midrule
      \textit{w/o sharing}& 232.62 & 194.14 & 354.59 & 336.03 \\
      \rowcolor{cyan!10}
      \textit{w sharing} & \textbf{232.88} & \textbf{194.88} & \textbf{354.83} & \textbf{336.09} \\
      \bottomrule
    \end{tabular}
  }%
  \caption{\textbf{Classifier Sharing Ablation Study.} Sharing the classifier between $s$ and $m$ outperforms using separate classifiers.}
  \label{tab:classifier_sharing}

\end{table}

\begin{table}[tb]
\centering
  \resizebox{0.7\linewidth}{!}{%

\begin{tabular}{cc | cc | cc} 
\toprule
\multicolumn{1}{c}{\multirow{3}{*}{$D^s$}} & \multicolumn{1}{c|}{\multirow{3}{*}{$D^m$}} & \multicolumn{2}{c|}{\textbf{COCO}} & \multicolumn{2}{c}{\textbf{Flickr30k}} \\
\cmidrule(lr){3-4} \cmidrule(lr){5-6}
 & &$s \rightarrow s$ & $z' \rightarrow z$ & $s \rightarrow s$ & $z' \rightarrow z$ \\
& & Sum R & Sum R & Sum R & Sum R \\
\midrule
\multicolumn{2}{c|}{CLIP} &194.62& - & 339.25 & -  \\
      \midrule
\cmark&\cmark& 222.64 & 190.86 & 352.21 & 331.23 \\
      &\cmark& \underline{230.60} & \underline{195.34} & \underline{354.59} & \underline{336.04} \\
\cmark&      & 222.00 & 189.78 & 351.43 & 327.58 \\
\rowcolor{cyan!10}

      &      & \textbf{232.88 }& \textbf{194.88} & \textbf{354.83} & \textbf{336.09} \\
\bottomrule
\end{tabular}
}
\caption{\textbf{Decomposer Weight Sharing Ablation.}
$D^s$ denotes the semantic embedding decomposer, and $D^m$ denotes the modality embedding decomposer.
A checkmark indicates that the corresponding decomposer weights are shared across modalities. Better performance is achieved when $D^s$ and $D^m$ are not shared across modalities.}
\label{tab:decomposer_weight_sharing_ablation}

\end{table}

\noindent\textbf{Alignment Loss Choices.}
Unlike rotation-based alignment~\cite{freenor2025steering}, which primarily improves pairwise correspondence, our goal is to preserve cross-modal ranking in a large candidate pool. 
Accordingly, we use an InfoNCE loss that aligns positives while contrasting against many negatives. 
As shown in Tab.~\ref{tab:alignment_loss_ablation}, replacing InfoNCE with positive-only objectives (e.g., $L_2$ or angular losses) reduces retrieval accuracy, suggesting that overly strong pairwise matching disrupts the global neighborhood structure required for retrieval.
\begin{table}[tb]
\centering
  \centering
  \resizebox{0.48\linewidth}{!}{%
  \begin{tabular}{l | r | r}
    \toprule
     & \multicolumn{1}{c|}{\textbf{COCO}} & \multicolumn{1}{c}{\textbf{Flickr30k}} \\
    \cmidrule(lr){2-3}
    $\mathcal{L}_{align}$ & \multicolumn{1}{c|}{$s \rightarrow s$} & \multicolumn{1}{c}{$s \rightarrow s$} \\
     & \multicolumn{1}{c|}{Sum R} & \multicolumn{1}{c}{Sum R} \\
    \midrule
    CLIP & 194.62  & 339.25\\
    \arrayrulecolor{gray!60}
    \midrule
    $L_2$  & 5.18   & 121.20 \\
    $Angular$    & 0.72   & 23.27  \\
    \rowcolor{cyan!10}
    $InfoNCE$ & \textbf{232.88} & \textbf{354.83} \\
    \arrayrulecolor{black}
    \bottomrule
  \end{tabular}
  }
    \caption{\textbf{Alignment Loss Choices.} We evaluate various alignment losses, with InfoNCE yielding the best performance.}
  \label{tab:alignment_loss_ablation}

  \end{table}

\noindent\textbf{Disentanglement Loss Choices.}
To examine how different inductive biases enforce feature disentanglement, we compare a geometry-driven orthogonality regularizer with a prediction-invariance objective based on adversarial learning. 
Specifically, for each embedding, we decompose the representation into a semantic component $s \in \mathbb{S}^{d-1}$ and a modality component $m \in \mathbb{R}^{d}$. 
For the orthogonality-based variant, we retain the modality-predictability term for $m$ and replace the adversarial confusion term on $s$ with a dot-product constraint:
\begin{equation}
\mathcal{L}_{\text{orth}}
=
\mathbb{E}_{i \in \{v,l\}}\!\left[\mathcal{L}_{\text{CE}}(C(m_i), y_i)\right]
+
\lambda\,\mathbb{E}\!\left[\left|s^\top m\right|\right],
\end{equation}
where $\mathbb{E}\!\left[\left|s^\top m\right|\right]$ encourages $m$ to lie in the tangent space of $s$ and prevents shared directional components between $s$ and $m$.
We treat $\mathcal{L}_{\text{ortho-var}}$ as a substitute for the adversarial objective and conduct a comparative study.
Evaluating decomposition-related metrics (L2M and RMG), we find that using $\mathcal{L}_{adv}$ is more effective for reducing the modality gap (Tab.~\ref{tab:disentanglement_loss_ablation}).



\begin{table}[tb]
  \centering
  \resizebox{1.0\linewidth}{!}{%
  \begin{tabular}{l | cccc | cccc} 
    \toprule
    \multicolumn{1}{c|}{\multirow{3}{*}{\textbf{Method}}} & \multicolumn{4}{c|}{\textbf{COCO}} & \multicolumn{4}{c}{\textbf{Flickr30k}} \\
    \cmidrule(lr){2-5} \cmidrule(lr){6-9}
    \multicolumn{1}{c|}{} &\multirow{2}{*}{Cos}&\multirow{2}{*}{L2M}&\multirow{2}{*}{RMG}& $s \rightarrow s$ &\multirow{2}{*}{Cos}&\multirow{2}{*}{L2M}&\multirow{2}{*}{RMG}& $s \rightarrow s$  \\
    \multicolumn{1}{c|}{} &&&& Sum R  &&&& Sum R  \\
    \midrule
    CLIP & 0.255& 0.821 & 0.563 & 194.62 & 0.278 & 0.767 & 0.543 & 339.25\\
    \arrayrulecolor{gray!60}
    \midrule
    \textit{w} $\mathcal{L}_{orth}$  & 0.641 & 0.168 & 0.265 & 232.77 & 0.631 & 0.081 & 0.270 & 354.71  \\
    \rowcolor{cyan!10}
    \textit{w} $\mathcal{L}_{adv}$   & \textbf{0.650} & \textbf{0.093} & \textbf{0.259} & \textbf{232.88} & \textbf{0.632} & \textbf{0.070} & \textbf{0.269} & \textbf{354.83} \\
    \arrayrulecolor{black}
    \bottomrule
  \end{tabular}
  }
    \caption{\textbf{Disentanglement Loss Ablation.} We find that $\mathcal{L}_{adv}$ yields better performance than $\mathcal{L}_{orth}$.}
  \label{tab:disentanglement_loss_ablation}

\end{table}

\begin{figure}[t]
    \centering
    \includegraphics[width=0.8\linewidth]{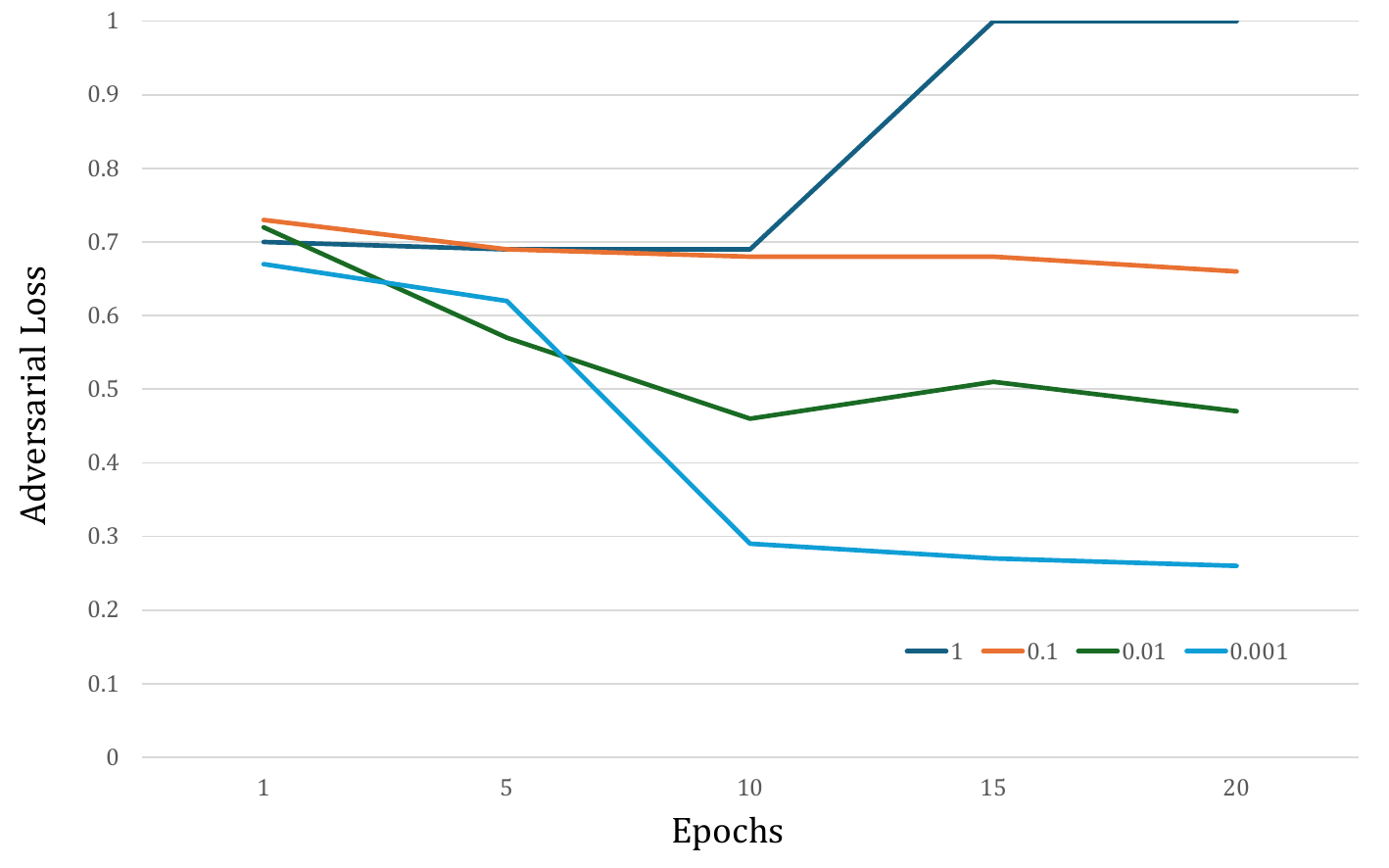}
    \caption{\textbf{Effect of adversarial weight $\lambda$ on training stability.} Training loss curves over epochs for different $\lambda$ values; excessively large $\lambda$ destabilizes optimization, motivating our choice of $\lambda=0.001$.}
    \label{fig:lambda}
\end{figure}

\noindent\textbf{Loss Hyperparameter $\lambda$.}
The adversarial loss weight in Eq.~\ref{eq:adv}, $\lambda$ is selected empirically.
As in prior adversarial training, overly large $\lambda$ leads to unstable optimization, as shown in Fig.~\ref{fig:lambda}.
We use $\lambda=0.001$ for stable training, chosen by monitoring loss trends during training.

Additionally, we provide an ablation study on the loss weights in Tab.~\ref{loss_weight_ablation}; 
Since the ablation for $\mathcal{L}_{adv}$ is already included in the supplement (Fig.~S1), we focus on $\mathcal{L}_{align}$ and $\mathcal{L}_{rec}$, where assigning a weight of 1.0 to both terms yields the better performance, as shown in Tab.~\ref{loss_weight_ablation}.

\begin{table}
  \centering
  \resizebox{1\columnwidth}{!}{

  \begin{tabular}{l|cc|cccc}
    \toprule
    Method&$L_{align}$&$L_{rec}$&I2T R@1&I2T R@5&T2I R@1&T2I R@5\\
    \midrule
CLIP&-&-&38.20&62.40&34.68&59.34\\
\midrule
SMDC&0.01&1.00&43.22&\underline{72.40}&\underline{43.88}&\textbf{72.64}\\
SMDC&0.10&1.00&\underline{43.32}&72.18&43.82&72.60\\		
SMDC&1.00&0.01&43.18&72.18&43.68&\underline{72.66}\\
SMDC&1.00&0.10&43.16&72.20&43.68&\underline{72.66}\\
SMDC&1.00&1.00&\textbf{43.48}&\textbf{72.70}&\textbf{44.22}&72.48\\
    \bottomrule
  \end{tabular}
  }
    \caption{\textbf{Loss Weight Ablation Study {while fixing $\mathcal{L}_{adv}$}.}}
  \label{loss_weight_ablation}

    \vspace{-17pt}
\end{table}

\begin{figure}[t]
    \centering
    \includegraphics[width=1\linewidth]{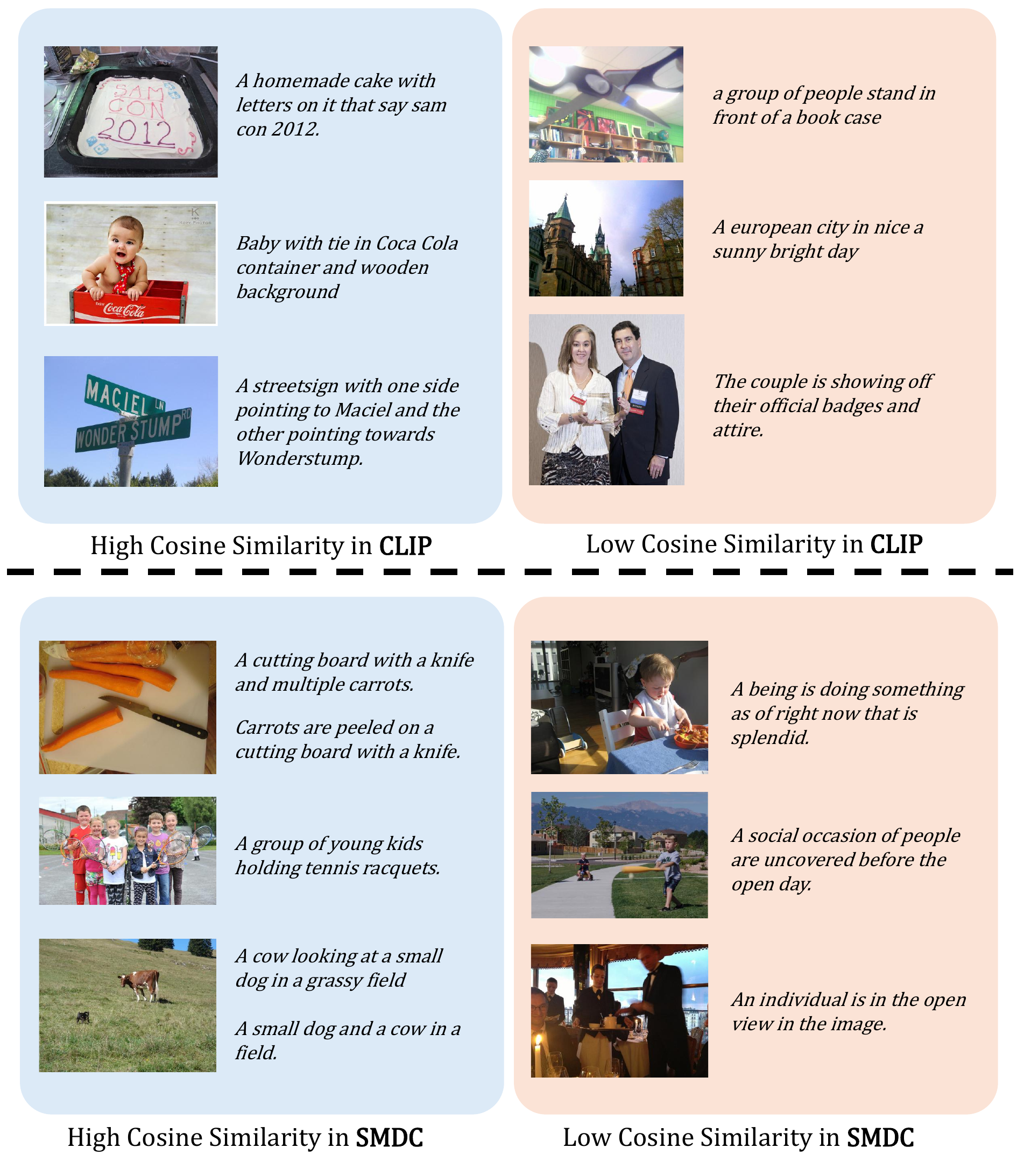}
    \caption{\textbf{Pairwise Vision-Language Pair Cosine Similarity in COCO Dataset.} CLIP shows ambiguity in the low-similarity region, whereas in SMDC, low cosine similarity more clearly indicates image-text mismatch.
    }
    \label{fig:cosine_sim}
\end{figure}

\begin{figure}[t]
    \centering
    \includegraphics[width=1\linewidth]{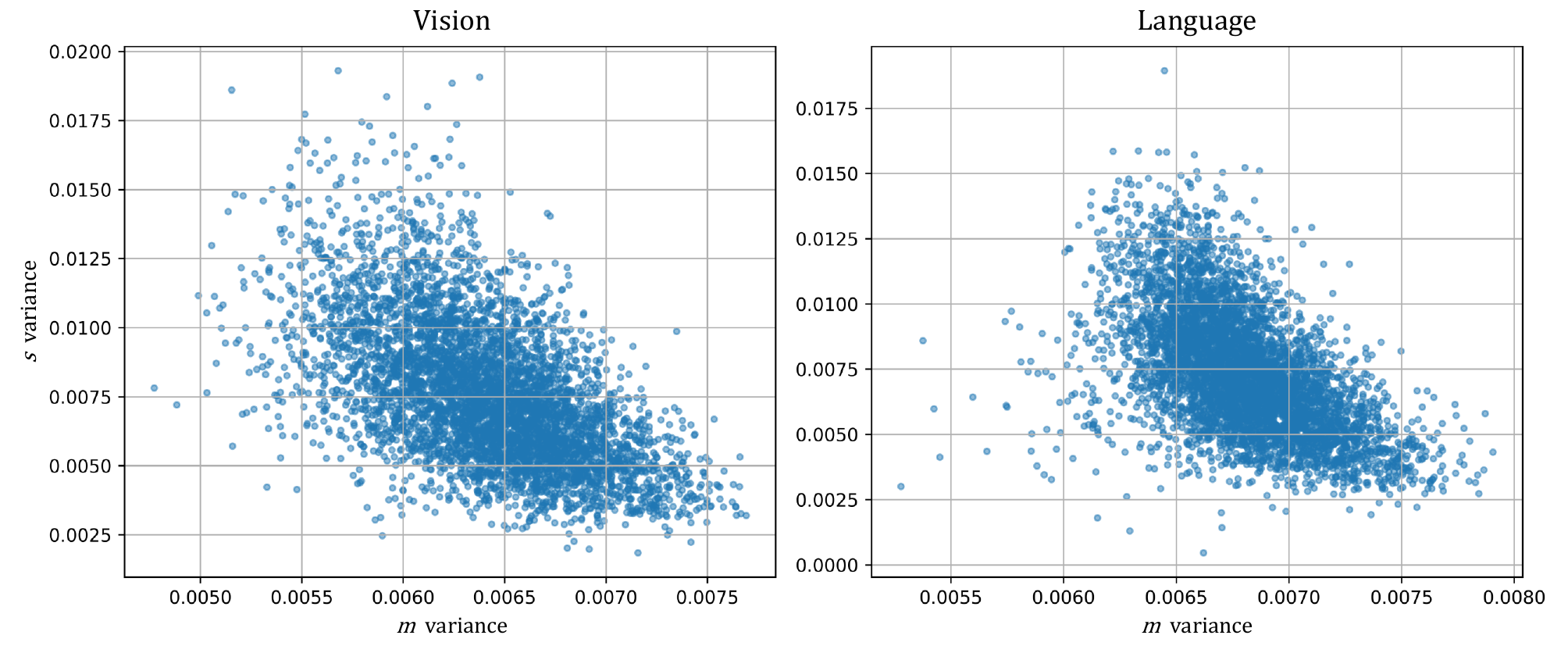}
    \caption{\textbf{Correlation analysis between the deviations of SMDC’s semantic and modality embeddings.} They shows a negative relationship between the two.
    }
    \label{fig:correlation_between_sm}
\end{figure}

\begin{figure}[t]
    \centering
    \includegraphics[width=1\linewidth]{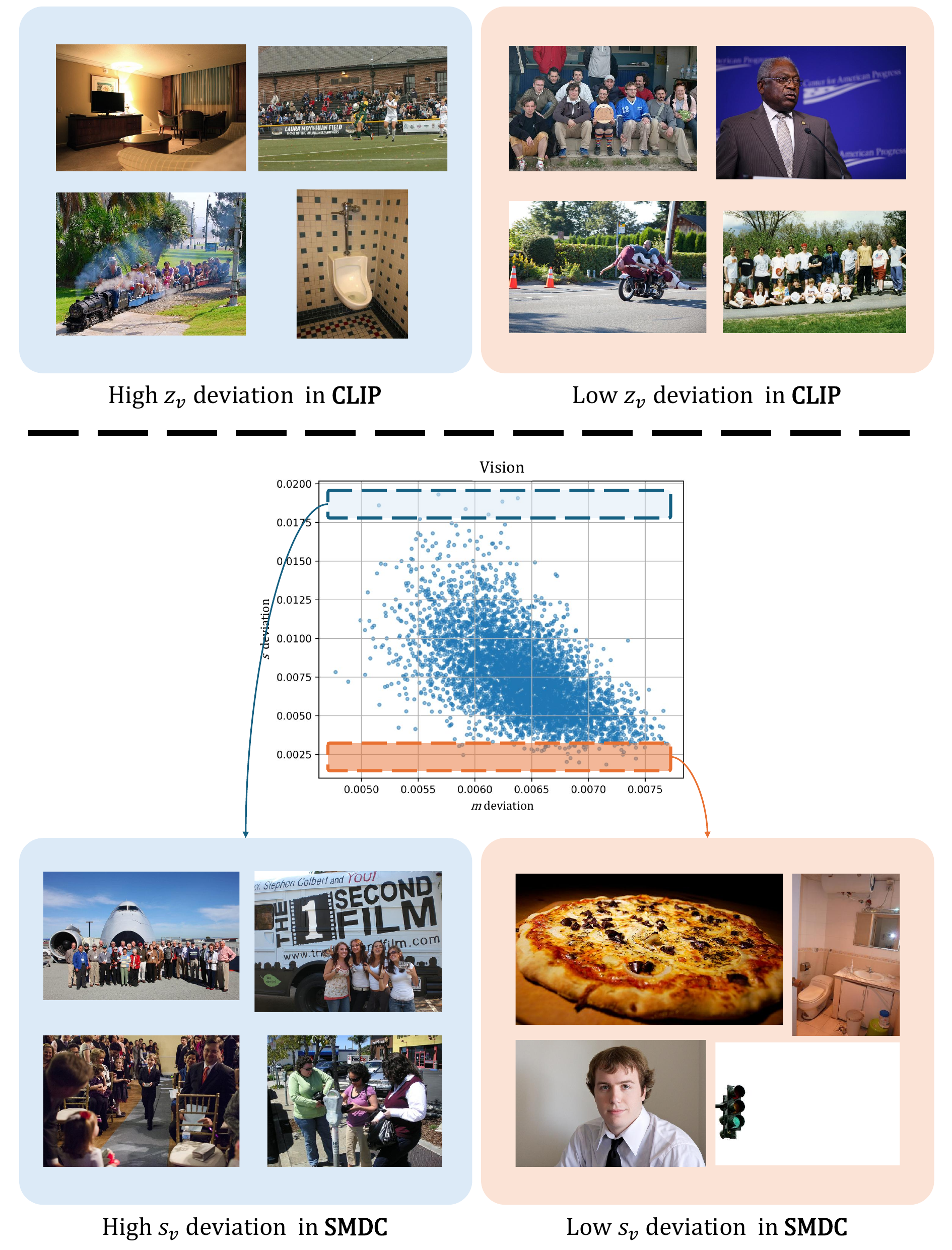}
    \caption{\textbf{Analysis of SMDC’s vision semantic embeddings reveals a clear relationship between deviation and image content.}
     Unlike CLIP, high-deviation semantic embeddings in SMDC correspond to images with richer semantics, whereas low-deviation embeddings are associated with visually simpler content.
    }
    \label{fig:vision_variance}
\end{figure}

\begin{figure}[t]
    \centering
    \includegraphics[width=1\linewidth]{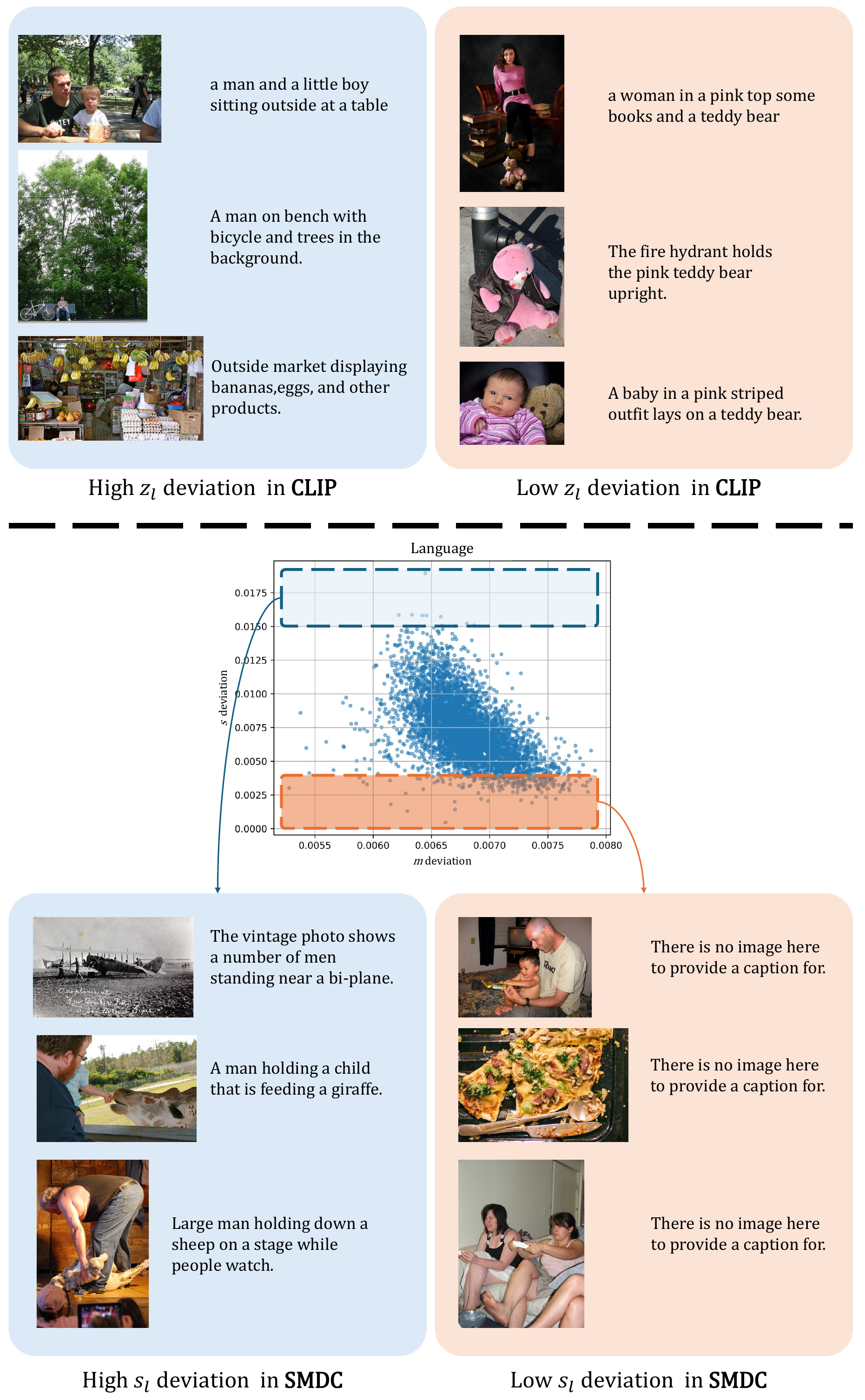}
    \caption{\textbf{Analysis of SMDC’s language semantic embeddings reveals a clear relationship between deviation and image content.}
    CLIP exhibits a bias in the low-deviation region, where pink-colored images frequently appear. In contrast, for SMDC, high-deviation semantic embeddings from language data correspond to more appropriate captions, whereas low-deviation embeddings are often associated with ``no image here to provide a caption for.''
    }
    \label{fig:language_variance}
\end{figure}

\begin{figure}[t]
    \centering
    \includegraphics[width=1\linewidth]{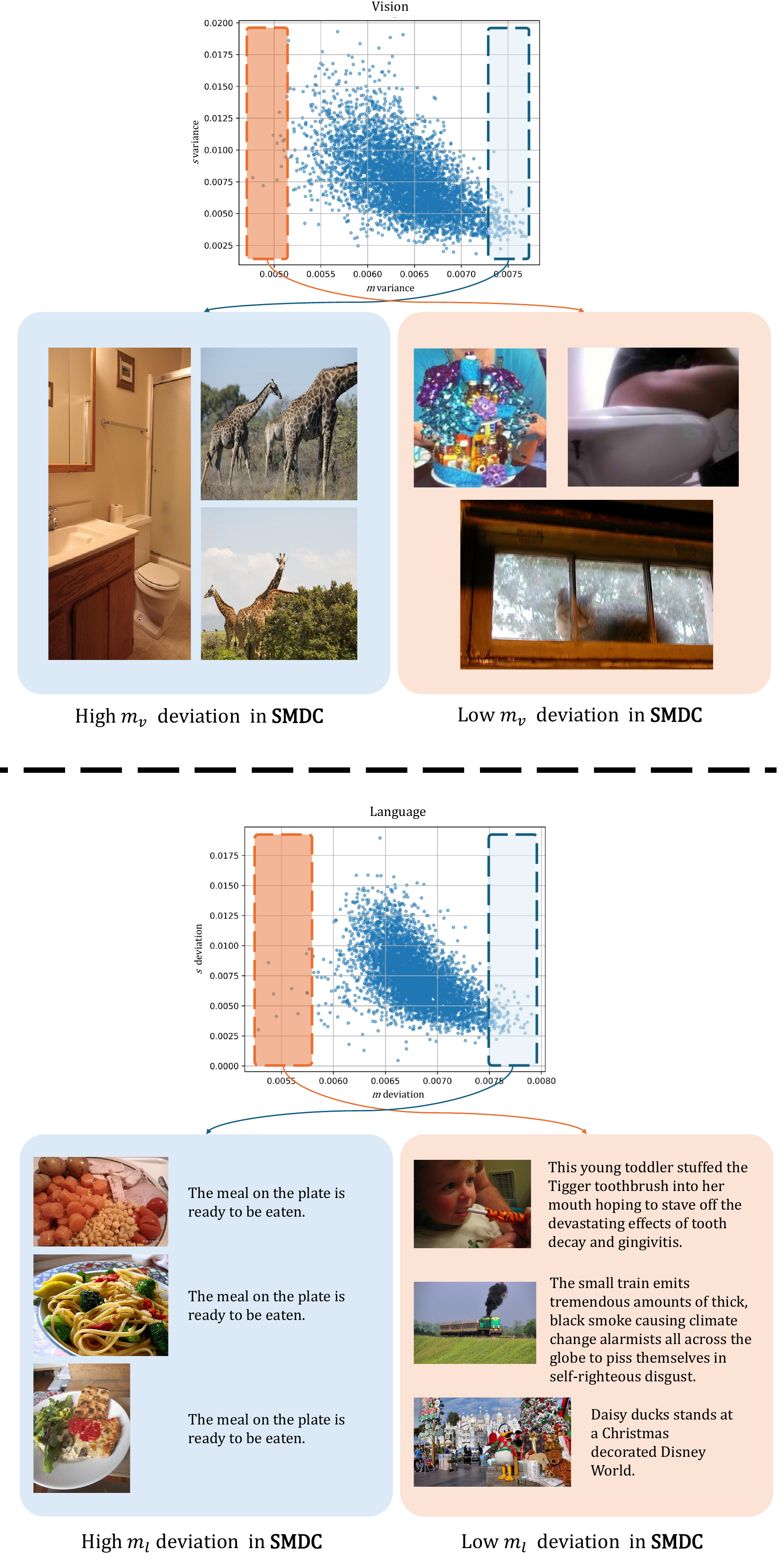}
    \caption{\textbf{Analysis of SMDC’s modality vectors reveals a clear relationship between deviation and image content.}
    For vision data, low-deviation modality vectors are associated with blurry and visually ambiguous samples, whereas high-deviation modality vectors correspond to sharp and clear images. For language data, low-deviation modality vectors correspond to detailed and well-matched captions, whereas high-deviation modality vectors are associated with overly simple captions.
    }
    \label{fig:modality_variance}
\end{figure}

\section{Additional Analysis}
We further analyze the original CLIP embeddings and the semantic embedding $s$ and modality vector $m$ learned by SMDC on the COCO dataset.

As illustrated in Fig.~\ref{fig:cosine_sim}, for the original CLIP embeddings $z$, image-text pairs with high cosine similarity generally correspond to well-matched semantics, whereas pairs with low cosine similarity often include either partially mismatched pairs or even semantically matched pairs assigned unexpectedly low similarity. In contrast, SMDC yields a clearer separation: pairs with high cosine similarity are semantically well aligned, while pairs with low cosine similarity are associated with clearly mismatched captions.

Beyond the global mean used in prior analyses of modality vectors~\cite{ModalityGap, zhang2024connect, I0T, schrodi2024two}, we observe that the modality vector $m$ in SMDC exhibits instance-wise deviation. We first examine its relationship with $s$ and find, as shown in Fig.~\ref{fig:correlation_between_sm}, that the deviations of $s$ and $m$ with respect to their means are negatively correlated. We then investigate how this correlation relates to the underlying data. 

For vision samples, CLIP does not show a clear semantic pattern with respect to embedding deviation. In contrast, for SMDC, high-deviation semantic embeddings $s_v$ tend to correspond to images containing richer semantics, whereas low-deviation $s_v$ is more often associated with visually simple images, as illustrated in Fig.~\ref{fig:vision_variance}.

A similar trend is observed for language samples. In SMDC, high-deviation $s_l$ tends to correspond to detailed captions that are well aligned with the paired image, whereas low-deviation $s_l$ is often associated with generic or weakly grounded captions such as ``no image here to provide a caption for,'' which may appear across multiple images and indicate poor image-text correspondence. In addition, unlike the vision-side observations in CLIP, we find a bias pattern in low-deviation CLIP samples, where both image and text embeddings frequently reflect pink-colored content, as shown in Fig.~\ref{fig:language_variance}.

Finally, we analyze the deviation of the modality vector $m$. On the vision side, low-deviation $m_v$ is often associated with blurry, unfocused, or visually ambiguous images, while high-deviation $m_v$ tends to correspond to sharp and visually clear images. Empirically, high-deviation $m_v$ examples sometimes share semantics with low-deviation $s_v$ examples, further supporting the negative correlation between the two. On the language side, low-deviation $m_l$ is typically associated with detailed and accurate captions, whereas high-deviation $m_l$ often corresponds to overly simple descriptions such as ``The meal on the plate is ready to be eaten.'' This again mirrors the relationship observed on the vision side, suggesting that low-deviation $s_l$ and high-deviation $m_l$ capture closely related cases across both modalities, as illustrated in Fig.~\ref{fig:modality_variance}.

\section{Limitations and Future Work}

Although SMDC effectively decomposes frozen vision-language embeddings into semantic and modality-specific components using the hypersphere-aware MTC reconstruction loss and the adversarial objective, several limitations remain.
First, as also discussed in prior modality-gap studies~\cite{ModalityGap,I0T,zhang2024connect}, SMDC relies on dataset-level statistics or lightweight training on target data.
This makes the current framework data-dependent, whereas CLIP-like models are often valued for their strong zero-shot transferability.
Developing a fully training-free or more broadly transferable decomposition strategy is therefore an important direction for future work.

Second, our supplementary analysis suggests that the mean and deviation patterns of the semantic embeddings and modality vectors can provide useful signals about sample specificity, long-tail behavior, or noisy content.
This indicates that SMDC may also be useful beyond modality-gap correction, for example in data filtering, data valuation, or reliability-aware dataset curation.
We leave a deeper investigation of these applications to future work.


\end{document}